\documentclass[preprint,12pt,authoryear]{elsarticle}

\usepackage{amssymb}
\usepackage{amsmath}

\usepackage{lineno}
\newcommand*\patchAmsMathEnvironmentForLineno[1]{%
  \expandafter\let\csname old#1\expandafter\endcsname\csname #1\endcsname
  \expandafter\let\csname oldend#1\expandafter\endcsname\csname end#1\endcsname
  \renewenvironment{#1}%
     {\linenomath\csname old#1\endcsname}%
     {\csname oldend#1\endcsname\endlinenomath}%
}%
\newcommand*\patchBothAmsMathEnvironmentsForLineno[1]{%
  \patchAmsMathEnvironmentForLineno{#1}%
  \patchAmsMathEnvironmentForLineno{#1*}%
}%
\AtBeginDocument{%
  \patchBothAmsMathEnvironmentsForLineno{equation}%
  \patchBothAmsMathEnvironmentsForLineno{align}%
  \patchBothAmsMathEnvironmentsForLineno{flalign}%
  \patchBothAmsMathEnvironmentsForLineno{alignat}%
  \patchBothAmsMathEnvironmentsForLineno{gather}%
  \patchBothAmsMathEnvironmentsForLineno{multline}%
}

\usepackage{bbm}
\usepackage{amssymb,amsfonts}
\usepackage{xcolor}
\usepackage{textcomp}
\usepackage{manyfoot}
\usepackage{booktabs}
\usepackage{listings}
\usepackage{bm}
\usepackage{makecell}
\usepackage{pifont}
\usepackage[hyphens]{url}
\usepackage{hyperref}
\usepackage{cleveref}
\usepackage{longtable}
\usepackage{caption}
\usepackage{multirow}
\usepackage{enumitem}

\newif\ifincluderesponse
\includeresponsefalse

\newif\ifincludebody
\includebodytrue

\newif\ifhighlight
\highlightfalse
\newcommand{\rev}[1]{\ifhighlight{\color{red}#1}\else#1\fi}
\newenvironment{revblock}{\ifhighlight\color{red}\fi}{}

\newcommand{\pageline}[1]{p.~\pageref{#1}, l.~\lineref{#1LN}}

\hypersetup{
    colorlinks=true,
    linkcolor=blue,
    filecolor=magenta,
    urlcolor=cyan,
    citecolor=blue, 
    pdftitle={Domain-Specific Robustness Evaluation of Vision-Language Models},
    pdfauthor={Mario Koddenbrock},
}

\journal{Image and Vision Computing}

\begin{document}

\newcommand\condon{\;|\;}
\newcommand\deepbench{\texttt{DeepBench}}
\newcommand\clip{\texttt{CLIP}}
\newcommand\siglip{\texttt{SigLIP}}
\newcommand\alignmodel{\texttt{ALIGN}}
\newcommand{\llava}{\texttt{LLaVA}}
\newcommand\gemma{\texttt{\mbox{Gemma 3}}}

\newcommand\acc{\textbf{Acc}}
\newcommand\mce{\textbf{mCE}}
\newcommand\rce{\textbf{rCE}}
\newcommand\mfr{\textbf{mFR}}
\newcommand\lfp{\textbf{LFP}}

\definecolor{customgreen}{HTML}{9ADE7B}
\definecolor{customred}{HTML}{FF8F8F}

\ifincluderesponse
    \section*{Response to Reviewers}
\addcontentsline{toc}{section}{Response to Reviewers}

\noindent\textbf{Manuscript:} IMAVIS-D-25-04059, \emph{Domain-Specific Robustness Evaluation of Vision-Language Models}\\[2pt]

We thank the Action Editor (AE) and Reviewer~\#2 for their careful and constructive comments.
We have revised the manuscript accordingly and describe the changes point by point below.
Two comments resulted in an improved analysis.
AE-1 revealed a model-configuration error affecting parts of two experiments; we corrected the configuration and repeated all affected evaluations.
The analysis requested in AE-2 showed that the original interpretation of the label-free metric was too strong, and we have narrowed the corresponding claim.

Reviewer comments are reproduced in \emph{italics}, followed by our response.
Page and line numbers refer to the revised manuscript.
To ease re-review, all relevant text changes in the revised manuscript are highlighted in \rev{red}.

\subsection*{AE-1: Reconcile the CLIP ViT-L/14 baseline numbers between Table 2 and Table 4 (e.g., Manufacturing 0.80 vs.\ 0.62, Medical 0.97 vs.\ 0.85). Either unify them or explicitly explain why they differ.}
\smallskip\noindent

The AE is correct.
The root cause is that Tables~\ref{tab:experiments_main_condensed} and~\ref{tab:finetuned_medical} load \nolinkurl{openai/clip-vit-large-patch14} through HuggingFace \texttt{transformers}, which is correctly configured, whereas Tables~\ref{tab:architecture_summary} and~\ref{tab:trainingdata_summary} instead load \texttt{ViT-L-14:openai} through \texttt{open\_clip}, which is not: OpenAI's CLIP weights were trained with QuickGELU, but this \texttt{open\_clip} configuration instantiates plain GELU.

The correct \texttt{open\_clip} configuration is \texttt{ViT-L-14-quickgelu}.
Its clean accuracy matches the \texttt{transformers} baseline of \autoref{sec:evalmodels} exactly in four of the six domains and differs by at most $0.02$ in the remaining two; the plain-GELU configuration differs by as much as $0.18$.
Tables~\ref{tab:experiments_main_condensed} and~\ref{tab:finetuned_medical} were therefore already correctly configured and required no change.

We subsequently checked every other checkpoint against the configuration associated with its pretrained weights, and found the same mismatch in six of seven models in the architecture study and three of six in the pretraining study.
It also explains the apparent advantage of the QuickGELU variant in the submitted manuscript: that was the only model in the comparison loaded with the activation function it was pretrained with.
We have therefore corrected the claim that the activation function improves robustness, and re-evaluated all affected checkpoints with the correct configuration, using the same sample sizes and corruption sets as before.
The four affected tables now use a consistent \clip{} \texttt{ViT-L/14} baseline: the \texttt{transformers} implementation in the five-model comparison, and the corresponding \texttt{open\_clip} \texttt{ViT-L-14-quickgelu} implementation in the CLIP-variant studies.
\emph{[Sections~\ref{sec:evalarchitecture} (\pageline{sec:evalarchitecture}), \ref{sec:evaltrainingdata} (\pageline{sec:evaltrainingdata}); Tables~\ref{tab:architecture_summary} (\pageline{tab:architecture_summary}) and~\ref{tab:trainingdata_summary} (\pageline{tab:trainingdata_summary}).]}

\subsection*{AE-2: Strengthen the LFP validation by reporting per-domain Spearman rank correlation between LFP-based and accuracy-based model rankings, instead of relying only on a pooled global Pearson r. Also fix the inconsistency in the main text that calls Figure 4 ``clean Acc vs.\ LFP'' while the caption states each point is a model-domain-corruption combination.}
\smallskip\noindent

The requested analysis changes the interpretation of the pooled correlation reported in the submitted manuscript.
The pooled $r = -0.90$ combines two distinct effects.
Within a fixed model and domain, increasing corruption severity decreases accuracy and increases the flip rate (median $r = -0.99$); this primarily measures the effect of corruption severity.
For label-free model selection, the relevant quantity is the association across models.
We now report this separately (median $r = -0.96$).
Agreement between model rankings is weaker (median Spearman $\rho = -0.65$; \texttt{Medical} $-0.30$).

We now report per-domain Spearman rank correlation for all three ranking comparisons in \autoref{tab:rank_agreement} and have revised the corresponding claim.
The correct sign holds in every one of the 18 domain--comparison cells; the results indicate that LFP can distinguish models with larger robustness differences, but is less reliable for ordering closely matched models, particularly in domains where model performance is tightly clustered.
The description of Figure~\ref{fig:correlation_all} in the main text has also been corrected to match the caption.
\emph{[Abstract; Section~\ref{sec:evalcorrelation} (\pageline{sec:evalcorrelation}); Table~\ref{tab:rank_agreement} (\pageline{tab:rank_agreement}); Figure~\ref{fig:correlation_all} (\pageline{fig:correlation_all}) caption; Conclusion (\pageline{sec:conclusion}).]}

\subsection*{AE-3: Add at least one validation experiment using real domain shift (e.g., real weather, day-night variation, or cross-dataset transfer) to show that the LLM-selected corruption set is predictive of actual degradation. If not feasible, narrow the claims about ``realistic visual conditions.''}
\smallskip\noindent

We have added a CODaN~\citep{lengyel2021zeroshot} day-to-night experiment.
We treat the day split as our usual clean reference set, where we apply the synthetic corruption set and compute \mce{} (supervised) and \lfp{} (label-free) as in every other domain; the night split, photographed under genuinely different conditions, provides a real, non-synthetic corruption, and the real degradation is the resulting drop in clean accuracy from day to night.
\lfp{} cannot be computed across this shift, since a night image is not a corrupted version of any specific day image, so it is only available on the synthetic (day) side.
Ranking the five VLMs by their synthetic robustness on the day split agrees with ranking them by the real day-to-night accuracy drop, both for \mce{} (Spearman $\rho = 0.90$) and for the label-free \lfp{} ($\rho = 0.90$).
The accuracy--\lfp{} relationship also holds when computed purely within the real night-split images (not across the shift), showing \lfp{} remains informative on genuinely degraded, non-synthetic data.
\emph{[Section~\ref{sec:evalrealshift} (\pageline{sec:evalrealshift}).]}

\subsection*{AE-4: Complete the evaluation protocol for autoregressive VLMs (LLaVA/Gemma 3): explain how generated text is converted to class probabilities, how input resolution is handled, and whether a single fixed prompt is used.}
\smallskip\noindent

Section~\ref{par:autoregressive} now specifies the autoregressive evaluation protocol in full.
A single fixed prompt is used, with only the label list varying across datasets.
Decoding is deterministic, and the generated string is mapped to a class using normalized Levenshtein distance with an acceptance threshold of $0.3$, allowing minor textual deviations while rejecting generations that do not sufficiently resemble any candidate label.
The resulting prediction is a one-hot class assignment and does \emph{not} yield a calibrated probability distribution over classes.
The input resolution is also specified for each model: images are rescaled to a fixed square without preserving aspect ratio, using $224\times224$ for all models except \gemma{}, for which only a $512\times512$ variant is available.
\emph{[Section~\ref{par:autoregressive} (\pageline{par:autoregressive}); Section~\ref{par:models} (\pageline{par:models}).]}

\subsection*{AE-5: Address rCE instability and missing values: explain the extreme rCE of 22.15 for RSICD-CLIP (or report absolute corruption errors instead), and clarify why some entries in Table 3 (e.g., mFR for BiomedCLIP/PubMedCLIP/XrayCLIP) are missing.}
\smallskip\noindent

The large rCE value results from how the metric is defined, not from an isolated bad measurement.
rCE normalizes by the baseline's corruption error above its clean error.
When the baseline changes little under corruption, this denominator approaches zero and the ratio becomes unstable.
The same behaviour occurs elsewhere in the results: the full-metric table in \autoref{tab:foundation_vlm_metrics} contains rCE values of 7.39, 9.76, 10.39, 13.27, 14.24, and 14.78, all in domains where the baseline degradation is small.
We now report absolute corruption error alongside rCE and explicitly note this limitation of the relative metric.

The ``--'' entries do not represent missing measurements.
Each domain-specialized model was evaluated only in its corresponding domain: the medical models on \texttt{Medical} and RSICD-CLIP on \texttt{Satellite}.
Because the original table displayed both domains as side-by-side column blocks, each specialist necessarily had undefined entries in the other block.
We have therefore separated the results by domain and clarified the evaluation scope in the table captions.
\emph{[Section~\ref{sec:evalfinetune} (\pageline{sec:evalfinetune}); Tables~\ref{tab:finetuned_medical} (\pageline{tab:finetuned_medical}) and~\ref{tab:finetuned_satellite} (\pageline{tab:finetuned_satellite}).]}

\subsection*{AE-6: Report variance or repeated-run information for the main results; the current tables contain no uncertainty estimates.}
\smallskip\noindent

We now report 95\% confidence intervals obtained by non-parametric bootstrap resampling over images (1000 replicates) for every model--domain combination.
We additionally test pairwise differences between the domain leader and each other model using a paired bootstrap.
Because all models are evaluated on the same images, each bootstrap replicate uses the same resampled image indices for all models, and the difference in performance is computed within the replicate.
A difference is considered significant at the 95\% level when the corresponding bootstrap interval excludes zero.
This paired analysis accounts for the fact that the model scores are obtained on identical image samples and is preferable here to judging significance from overlap of marginal confidence intervals.

Across the six domains, all 24 leader-versus-model comparisons are significant at the 95\% level for mCE, the primary robustness metric.
For clean accuracy, 21 of 24 comparisons are significant.
We revised the wording for the three non-significant comparisons (\gemma{} versus \clip{} on \texttt{Satellite}, and \llava{} versus \gemma{} on \texttt{Driving} and \texttt{People}) and retained the original conclusions for the remaining comparisons.
Confidence intervals for all clean \acc{} and mCE estimates are reported in \ref{app:foundation_vlm_metrics}.
\emph{[Section~\ref{sec:evalmodels} (\pageline{sec:evalmodels}); \ref{app:foundation_vlm_metrics} (\pageline{app:foundation_vlm_metrics}); Tables~\ref{tab:experiments_main_condensed} (\pageline{tab:experiments_main_condensed}), \ref{tab:finetuned_medical} (\pageline{tab:finetuned_medical}), \ref{tab:architecture_summary} (\pageline{tab:architecture_summary}) and~\ref{tab:trainingdata_summary} (\pageline{tab:trainingdata_summary}).]}

\subsection*{AE-7: In the introduction, clearly list the extensions over the prior KI2025 conference version rather than describing them only in the cover letter.}
\smallskip\noindent

We have added a paragraph entitled ``Relation to the conference version'' at the end of Section~\ref{sec:intro}.
The conference version studied contrastive VLMs along three research questions.
The journal article now lists the following extensions explicitly~\citep{koddenbrock2025domain}: (i) corruption selection validated across eleven LLMs via a whitelist/blacklist plausibility check; (ii) a sensitivity analysis of the robustness rankings with respect to the corruption-selecting LLM; (iii) the model set extended to autoregressive VLMs; (iv) an analysis of domain-specific fine-tuning; (v) evaluation of efficient MobileCLIP variants and a training-free adapter-tuned \clip{}; (vi) an analysis of pretraining-data composition; (vii) separate validation of the label-free evaluation, with a failure-mode and confidence analysis and a cross-family consistency check; (viii) a common vicinal-learning formulation of the metrics, with \rce{} and \mfr{} reported alongside \mce{}; (ix) validation against a real, non-synthetic domain shift; and (x) bootstrap confidence intervals with per-domain significance and rank-agreement analyses, replacing the point-estimate-only reporting of the conference version.
Extensions (ii), (v), (ix) and (x) were added as part of the present revision.
\emph{[Section~\ref{sec:intro} (\pageline{sec:intro}), ``Relation to the conference version''.]}

\subsection*{Reviewer \#2}

\subsection*{R2-1: Clarify DeepBench's relationship with existing robustness benchmarks (e.g., ImageNet-C, ImageNet-R, or other VLM-specific evaluations) and how it complements or differs from them; better justify the selection criteria for the five VLMs and why this subset is representative of the broader landscape; and discuss whether the findings would generalize to newer or significantly larger models.}
\smallskip\noindent

We have expanded the discussion in Section~\ref{sec:relatedwork} to compare \deepbench{} with ImageNet-C/-P~\citep{hendrycks2019robustness}, ImageNet-R~\mbox{\citep{hendrycks2021many}}, and WILDS~\citep{koh2021wilds}, and to clarify that these approaches are complementary.
ImageNet-C/-R and WILDS are each a specific, fixed labeled dataset (a fixed corruption suite or a fixed pre-collected distribution shift), which enables standardized comparison across studies but only characterizes that one dataset.
\deepbench{}, by contrast, is a framework, not a dataset: it derives a corruption set for whatever dataset and deployment domain a practitioner supplies, requires no pre-existing out-of-distribution shift for that domain, and can be applied without ground-truth labels.
We state the corresponding limitation explicitly: \deepbench{} scores from different domains are not directly comparable in the way ImageNet-C scores are across studies, so the framework is intended for domain-specific robustness assessment and model selection rather than as a cross-domain leaderboard.

Section~\ref{par:models} now states the model-selection criteria explicitly (coverage of both contrastive and autoregressive paradigms, and public availability as off-the-shelf backbones) and clarifies the limits of this model set.
Five models per domain are enough to distinguish clearly robust from clearly non-robust behaviour, but not to draw conclusions about scaling with parameter count, and rank statistics over five models have correspondingly low power.
We therefore do not claim that the observed model ranking generalizes to newer or substantially larger models; the methodological framework itself remains model-agnostic.
\emph{[Section~\ref{sec:relatedwork} (\pageline{sec:relatedwork}), ``Relation to Established Robustness Benchmarks''; Section~\ref{par:models} (\pageline{par:models}).]}

\subsection*{R2-2: Discuss whether the DeepBench framework and the proposed metrics (specifically LFP) remain valid and effective for parameter-efficient adapter-based methods (e.g., Ta-Adapter, PR 2024) and vision-language distillation/compression techniques (e.g., DC-CLIP, PR 2025), i.e.\ whether the introduction of task-aware encoders or the compression of feature spaces via distillation affects the reliability of the unsupervised robustness metrics.}
\smallskip\noindent

We added experiments covering both settings raised by the reviewer.
By construction, \lfp{} requires only a deterministic image-to-label mapping under a fixed prompt, so it applies to adapted and efficient models without modification; the relevant empirical question is whether its association with accuracy is preserved for these families.

For the efficient-model setting, we evaluate two variants of \texttt{MobileCLIP}~\citep{vasu2024mobileclip}, which combine compact architectures with multi-modal reinforced training based on knowledge transfer from larger vision-language models.
For adaptation, we evaluate Tip-Adapter~\citep{zhang2022tip} on the frozen CLIP ViT-L/14 backbone: it caches CLIP image features from sixteen labelled images per class (excluded from the test set) and blends similarity-based predictions from this cache with the original zero-shot CLIP predictions; no gradient-based training is performed, and we use the hyperparameters recommended in \citet{zhang2022tip}.
This makes Tip-Adapter the only model in this comparison with any exposure to labelled target-domain data; the CLIP baseline and both MobileCLIP variants remain fully zero-shot, which we now state explicitly alongside its accuracy gains.
The new subsection reports clean performance and robustness for both families: Tip-Adapter improves both clean accuracy and robustness relative to its CLIP backbone, whereas the MobileCLIP variants exhibit strongly domain-dependent robustness.
\emph{[Section~\ref{sec:evaladaptcompress} (\pageline{sec:evaladaptcompress}), Table~\ref{tab:adapt_compress} (\pageline{tab:adapt_compress}).]}

We additionally evaluated the within-model accuracy--\lfp{} association for every model family considered in the paper: foundation VLMs, architectural variants, pretraining variants, the adapter, and the MobileCLIP variants.
Across all $120$ model--domain combinations, the correlation is negative (median $r = -0.99$, mean $-0.95$, weakest case $-0.71$).
Within the models evaluated here, we therefore find no evidence that either training-free adaptation or the use of efficient MobileCLIP variants weakens the relationship between \lfp{} and accuracy.
\emph{[Section~\ref{par:lfpcompression} (\pageline{par:lfpcompression}).]}

\subsection*{R2-3: The framework relies on a single reference LLM (GPT-4o) to select corruptions, a potential bottleneck; provide a more rigorous sensitivity analysis of how much the final robustness ranking of the VLMs changes if a different LLM is used to generate the corruption strategy.}
\smallskip\noindent

We added a sensitivity analysis using a second reference LLM, \texttt{Llama-3.3-70B}~\citep{dubey2024llama}, chosen because it produced plausible, zero-violation selections in the selection analysis (Table~\ref{tab:model_violations_combined}) and therefore provides an appropriate alternative to \texttt{GPT-4o}~\citep{openai2023gpt4}.
We re-evaluated all five VLMs (\clip{}, \siglip{}, \alignmodel{}, \llava{}, \gemma{}) under this LLM's corruption sets across all six domains; the two LLMs select overlapping but non-identical sets, with several differences at the domain level.
Despite these differences, the robustness ranking is identical in five of six domains (Spearman $\rho = +1.0$), and the corresponding \mce{} values are highly correlated overall (Pearson $r = 0.994$ across all 30 model-domain cells; Table~\ref{tab:llm_sensitivity}).
The one exception, \texttt{Manufacturing}, is not a genuine disagreement: \siglip{} and \alignmodel{} are separated by less than $0.005$ \mce{} under both corruption sets, and their order flips only because they are effectively tied.
\emph{[Section~\ref{par:llmsensitivity} (\pageline{par:llmsensitivity}); Table~\ref{tab:llm_sensitivity} (\pageline{tab:llm_sensitivity}).]}

\subsection*{R2-4: LFP measures prediction consistency rather than correctness (a model could be consistently wrong, giving a low LFP but poor robustness); discuss this distinction more clearly and clarify under what conditions LFP might fail as a proxy, e.g.\ for poorly calibrated models or for semantically similar classes.}
\smallskip\noindent

We agree that prediction consistency and correctness are distinct, and added an empirical analysis of this failure mode in Section~\ref{par:lfpfailure}.
We define an image as \emph{consistently wrong} when the clean prediction is incorrect and the prediction changes only rarely under corruption (flip rate below $0.1$), exactly the case where a low \lfp{} co-occurs with an incorrect prediction.

In aggregate this is minor: across the 30 model--domain pairs, the median flip-rate gap between misclassified and correctly classified inputs is $+0.18$ (inverted in only 2 pairs), and a median of $2.3\%$ of low-flip images are in fact wrong.

It becomes severe for \llava{} on \texttt{Medical}: $37\%$ of images are consistently wrong at flip rate $0.00$, because for 280 of these 298 images \llava{} predicts the same class under every corruption.
\lfp{} therefore reports maximal stability for a degenerate predictor, exactly the failure mode the reviewer identified.

Both cases can be diagnosed without labels.
As an additional label-free diagnostic, we now report the number of distinct classes each model predicts over the test set; the \texttt{Medical} failure is accompanied by a collapse to very few predicted classes, so this count flags prediction collapse alongside \lfp{}.

For the contrastive models, where a score is available per class, confidence explains what \lfp{} misses: stable-but-wrong predictions carry mean top-1 confidence $0.78$, as high as correct predictions ($0.76$) and far above the errors \lfp{} does catch ($0.51$).
\lfp{} thus specifically misses \emph{over-confident} errors.
This is not, however, explained by overall calibration quality: the consistently-wrong share does not correlate with expected calibration error across models (Spearman $\rho = -0.04$).
An analogous confidence analysis is unavailable for the autoregressive models, whose outputs carry no score.
We did not analyze whether confusions concentrate among semantically similar classes: that would require class-score distributions, retained only for the models added in this revision, so we leave it to future work.
\emph{[Section~\ref{par:lfpfailure} (\pageline{par:lfpfailure}).]}

\subsection*{R2-5: In Section 4.3, domain-specific fine-tuning (e.g., BiomedCLIP, RSICD-CLIP) improves clean accuracy but often harms robustness (higher mCE); this significant finding warrants deeper analysis, and the authors should speculate on why this trade-off occurs.}
\smallskip\noindent
We have expanded the discussion of this result and distinguish two effects that were not sufficiently separated in the submitted manuscript.
The medical models form a graded series: \texttt{BiomedCLIP}~\citep{zhang2023biomedclip}, trained on broad biomedical data, has clean accuracy and corruption error close to the baseline; \texttt{PubMedCLIP}~\citep{eslami2023pubmedclip}, adapted to a narrower medical domain, performs somewhat worse on both; and the radiography-specific \texttt{XrayCLIP}~\citep{chen2024chexagent} performs poorly across the broader medical domain.
This is consistent with a robustness cost from increasingly narrow specialization, though the models also differ in training data and architecture, so we do not attribute the effect to corpus breadth alone.

The results further separate genuine corruption sensitivity from reduced domain coverage.
\texttt{PubMedCLIP} and \texttt{RSICD-CLIP} retain competitive clean accuracy but show larger corruption-induced degradation, i.e.\ true robustness loss.
\texttt{XrayCLIP}, in contrast, already performs poorly on clean inputs from the non-radiographic modalities, so its high \mce{} reflects poor domain coverage as much as corruption sensitivity; its low \rce{} of 0.51 is consistent with the model already operating near its clean-performance floor.
We have revised the manuscript to make this distinction explicit and to avoid reading a high \mce{} as evidence of fragility without first checking clean target-domain coverage.
\emph{[Section~\ref{sec:evalfinetune}, ``Interpreting specialization and robustness'' (\pageline{par:whyspecialization}).]}
    \clearpage
\fi

\begin{frontmatter}



\title{Domain-Specific Robustness Evaluation of Vision-Language Models}

\author{Mario Koddenbrock\corref{cor1}}
\ead{mario.koddenbrock@htw-berlin.de}

\author{Rudolf Hoffmann}

\author{David Brodmann}

\author{Erik Rodner\corref{cor1}}
\ead{erik.rodner@htw-berlin.de}

\cortext[cor1]{Corresponding author}

\affiliation{
    organization={Fachbereich 2, KI-Werkstatt, University of Applied Sciences (HTW) Berlin},
    addressline={Wilhelminenhofstraße 75A},
    city={Berlin},
    postcode={12459},
    country={Germany}
}


\linenumbers
\let\makeLineNumber\relax
\begin{abstract}

Robustness evaluation of computer vision and vision-language models (VLMs) remains a critical challenge, particularly when models are deployed in domain-specific settings that differ significantly from their training distributions.
While existing benchmarks target generic corruptions or adversarial attacks, they offer limited insight into how models perform under realistic visual conditions, such as lighting variability in handheld photography or anatomical variation in medical imaging.
Additionally, the increasing reliance on large pretrained foundation models with opaque data pipelines complicates the analysis of potential failure modes.
In this work, we introduce \deepbench, a framework for evaluating domain-specific robustness without requiring labeled data.
Given a high-level description of the deployment environment, a large language model (LLM) selects a context-relevant corruption set that simulates expected visual variability.
The framework supports both standard accuracy-based metrics and an unsupervised measure of prediction consistency, the label-flip probability (LFP), enabling robustness analysis even in data-scarce applications.
We systematically benchmark five popular VLMs-\clip, \siglip, \alignmodel, \llava, and \gemma—across six real-world domains.
Our results show that robustness and performance vary significantly by use case: no single model dominates across all domains, \rev{and we report every comparison with bootstrap confidence intervals and per-domain significance tests}.
These findings underscore the importance of domain-specific evaluation, which captures failure modes that generic robustness benchmarks may overlook.
\rev{To check that the synthetic corruptions reflect real degradation, we further show that ranking models by their synthetic robustness agrees with ranking them by their accuracy drop under a genuine day-to-night distribution shift.}
Furthermore, we validate LFP as a practical proxy for accuracy under corruption\rev{: it separates robust from non-robust models across domains, although we identify and characterise a failure mode in which over-confident, poorly calibrated errors go undetected}.
We release our framework as open-source software on \url{https://github.com/ml-lab-htw/deepbench}.

\end{abstract}



\begin{keyword}
Vision-Language Models\sep Robustness Evaluation\sep Domain Shift\sep Benchmark



\end{keyword}

\end{frontmatter}

\linenumbers
\let\makeLineNumber\relax


\ifincludebody

\section{Introduction}\label{sec:intro}
Robustness has long been a central concern in the development and deployment of computer vision models, with numerous studies proposing general-purpose evaluation strategies and benchmarks for common corruptions and adversarial attacks~\citep{hendrycks2019robustness,taori2020measuring,yin2019fourier,croce2020robustbench}.
While these standard benchmarks have significantly advanced our understanding of robustness in controlled or synthetic scenarios, they often overlook the \emph{domain-specific} factors that arise in real-world scenarios.
Hence, even high-performing models can fail when facing new contexts, such as specialized manufacturing processes or unique medical imaging conditions, that diverge from the distribution seen during training~\citep{wang2024sober}.

This challenge becomes increasingly important with the growing adoption of large VLMs trained on massive, weakly curated datasets scraped from the internet~\citep{bommasani2021opportunities}, which may introduce a strong bias toward common or popular imagery.
Although these models excel at generic tasks (e.g., zero-shot image classification and retrieval), they may exhibit reduced reliability on domains where object appearance, environmental variability, or imaging protocols differ sharply from the data seen during pretraining~\citep{zheng2023preventing}.

In practice, VLMs are commonly used as foundation models from public repositories like Hugging Face.
While this approach offers powerful generalization capabilities and minimizes annotation costs, it also creates new barriers: model developers and practitioners typically lack access to critical details such as training datasets, augmentation pipelines, or data filtering criteria.
Popular models such as \clip~\citep{radford2021learning} and \siglip~\citep{zhai2023sigmoid} offer limited transparency about their training processes~\citep{bommasani2021opportunities}, making it difficult to anticipate how they will perform in unfamiliar environments-even if they excel on standard robustness benchmarks.

To address these limitations, we propose \deepbench{} (see Fig.~\ref{fig:deepbench_overview}), a framework for domain-specific robustness evaluation of pretrained computer vision models (including VLMs), enabling assessment under realistic, unlabeled conditions tailored to the deployment environment.
Our approach combines an LLM-guided corruption generation process with quantitative robustness evaluation metrics.
Practitioners provide a high-level description of their deployment domain-including imaging conditions, expected variability, and application constraints-and \deepbench{} translates this into a structured set of image corruptions simulating real-world challenges.

We complement conventional performance measures - \emph{balanced accuracy} (Acc) and the area under the receiver-operating-characteristic curve (AUC) - with two corruption-robustness metrics: \emph{mean corruption error} (mCE) and \emph{relative corruption error} (rCE).
Finally, we use the \emph{label-flip probability} (LFP) to quantify prediction consistency, i.e., the likelihood that a perturbation changes the model's output.
Because \rev{LFP} is label-agnostic, it enables robustness evaluation in settings where ground-truth annotations are scarce or costly.

\begin{figure}[t]
    \centering
    \includegraphics[width=\linewidth]{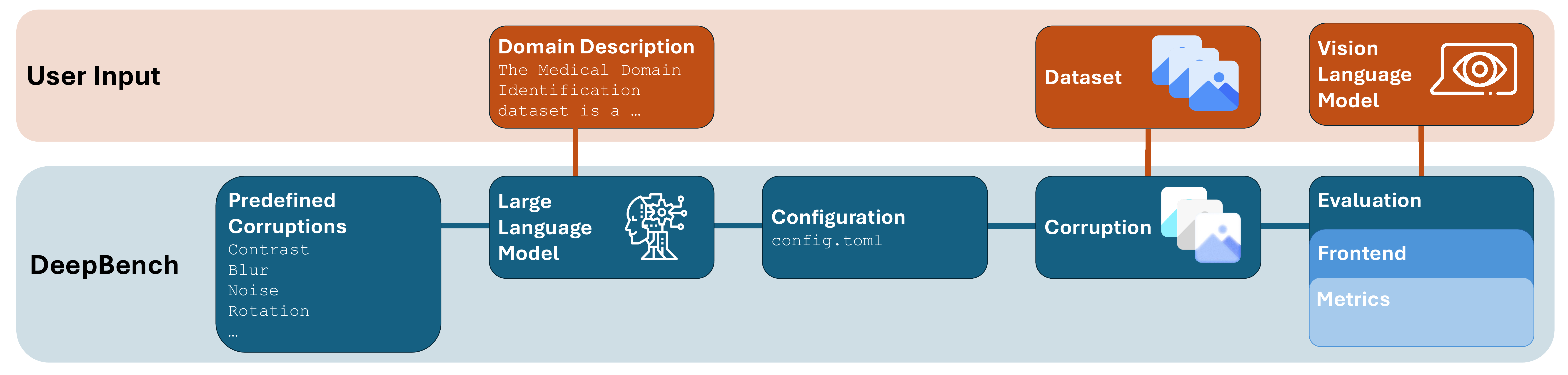}
    \caption[Overview of the \deepbench{} framework]{Overview of the \deepbench{} framework. A predefined set of corruption methods and a domain-specific description are used to prompt a LLM, which outputs a tailored set of image corruptions. These are applied to a dataset, and model performance is evaluated under various perturbations.
    Results are stored and visualized through an interactive frontend}
    \label{fig:deepbench_overview}
\end{figure}

With \deepbench{} we conduct, to our knowledge, the first large-scale zero-shot \emph{domain-specific} robustness study of VLMs.  
The benchmark covers five widely used foundations-\clip, \siglip, \alignmodel, \llava, and \gemma-tested across six diverse real-world domains.
Beyond the off-the-shelf checkpoints, we systematically evaluate numerous architectural variants obtained by modifying patch granularity, input resolution, and training regimes (including domain-specific fine-tuning).  
Further, we show that prediction consistency can serve as a \rev{practical} proxy for supervised performance under corruption \rev{in most domains, and we characterise the conditions under which it fails}.
The framework is modular, open-source, and designed to support large-scale benchmarking.
Its backend and frontend components are independent, enabling integration with custom datasets, models, and workflows.
\\

\noindent
Our contributions are summarized as follows:
\begin{enumerate}
    \item \textbf{An open-source framework for domain-specific robustness evaluation.} 
    	\deepbench{} Enables unsupervised robustness benchmarking using LLM-guided corruption generation tailored to deployment scenarios.

    \item \textbf{A cross-model validation of LLM-guided corruption generation.}
        Using a diverse set of open- and closed-source LLMs, we show that corruption strategies remain stable and context-aware across domains and architectures, enabling reliable simulation of real-world domain shifts.
        \rev{We further show that the resulting robustness ranking is insensitive to the choice of corruption-selecting LLM.} (\autoref{sec:evalspec})


    \item \textbf{A systematic analysis of VLMs under domain shift.} 
    	We benchmark the robustness of five popular VLMs (\clip, \siglip, \alignmodel, \llava, and \gemma) under domain-specific corruptions across six real-world datasets.
        (\autoref{sec:evalmodels})
    
    \item \textbf{A study on the impact of domain-specific fine-tuning.}
        We show that task-level fine-tuning on in-domain data does \emph{not} yield consistent gains in corruption robustness.
        (\autoref{sec:evalfinetune})

    \item \rev{\textbf{A study on adaptation and compression.}
        We show that a training-free adapter improves both clean accuracy and robustness, unlike domain-specific fine-tuning, whereas distillation-based compression affects robustness in a domain-dependent way.
        (\autoref{sec:evaladaptcompress})}

    \item \textbf{A study on the influence of model architecture.}
        Our results show that transformer-based architectures surpassed convolutional baselines in both clean balanced accuracy and mCE;
        \rev{these robustness gains were reinforced by higher input resolution, while changes in patch granularity produced domain-specific effects with no universally optimal setting}.
        (\autoref{sec:evalarchitecture})

    \item \textbf{A study on the role of pretraining data composition.}
        Experiments reveal that careful curation and domain relevance of pretraining data matter more for robustness than raw dataset size alone.
        (\autoref{sec:evaltrainingdata})

    \item \textbf{A validation of label-free robustness analysis, and an account of when it fails.}
        \rev{We show that prediction consistency, quantified by LFP, correlates with supervised accuracy in most domains, establishing it as a practical, annotation-free proxy for robustness evaluation. We also characterise its failure mode and tie it to calibration: LFP misses over-confident errors, so it is least reliable for poorly calibrated predictions.}
        (\autoref{sec:evalcorrelation})

    \item \rev{\textbf{A validation against a real, non-synthetic domain shift.}
        We test whether robustness measured under the LLM-selected synthetic corruptions is predictive of the degradation VLMs suffer under a genuine day-to-night distribution shift, using a matched day/night dataset with a fixed label space.
        (\autoref{sec:evalrealshift})}

\end{enumerate}

\begin{revblock}
\linelabel{sec:introLN}
\paragraph{Relation to the conference version}
A preliminary version of this work appeared at KI~2025~\citep{koddenbrock2025domain}, which introduced \deepbench{} and studied contrastive VLMs along three research questions.
The present article extends it substantially:
(i) corruption selection validated across \emph{eleven} LLMs via a whitelist/blacklist plausibility check (\autoref{sec:evalspec});
(ii) sensitivity of the robustness rankings to the corruption-selecting LLM quantified (\autoref{par:llmsensitivity});
(iii) the model pool extended to \emph{autoregressive} VLMs (\llava{}, \gemma{}) (\autoref{par:autoregressive});
(iv) domain-specific fine-tuning and its robustness effect studied (\autoref{sec:evalfinetune});
(v) robustness of a distillation-compressed VLM and a training-free adapter-tuned \clip{} studied (\autoref{sec:evaladaptcompress});
(vi) influence of pretraining-data composition studied (\autoref{sec:evaltrainingdata});
(vii) the label-free evaluation validated as a separate contribution, with a calibration-based failure analysis and a cross-family consistency check (\autoref{sec:evalcorrelation}, \autoref{par:lfpcompression});
(viii) metrics placed on a common vicinal-learning footing, with \rce{} and \mfr{} reported alongside \mce{};
(ix) corruption sets validated against a real, non-synthetic domain shift (\autoref{sec:evalrealshift});
and (x) every model comparison reported with bootstrap confidence intervals and per-domain significance and rank-agreement tests.
\end{revblock}

\section{Related Work}\label{sec:relatedwork}

\paragraph{General Robustness in Computer Vision}
Robustness has long been a central topic in computer vision, driven by the need to ensure stable performance under real-world variability.
Efforts to measure and improve robustness against common corruptions and adversarial attacks date back to benchmarks like ImageNet-C and ImageNet-P~\citep{hendrycks2019robustness}, as well as work on adversarial examples~\citep{goodfellow2015explaining}.
Later studies revealed that even mild natural distribution shifts can substantially degrade performance~\citep{taori2020measuring}.
While these efforts provide valuable insights, they largely focus on \emph{general-purpose} corruptions, overlooking how domain-specific factors can reduce model reliability in real-world applications.

\paragraph{Robust Learning Approaches}
Improving robustness often involves modifying the training process, for instance via adversarial training~\citep{madry2018towards}, distributionally robust optimization (DRO)~\citep{duchi2019distributionally}, or advanced data augmentation~\citep{cubuk2019autoaugment,lim2019fast,yin2019fourier}.
Such methods typically aim to harden models against diverse perturbations.
However, they are no guarantee for resilience and should therefore be assessed post-hoc, regardless of the training method.

\paragraph{Robustness of VLMs}
VLMs such as \clip{}~\citep{radford2021learning}, \alignmodel{}~\citep{jia2021scaling}, and \siglip{}~\citep{zhai2023sigmoid} have demonstrated strong zero-shot capabilities and high robustness, leveraging large-scale image-text pretraining with diverse data distributions~\citep{fang2022data}.
While open-source variants like \texttt{OpenCLIP}~\citep{ilharco_gabriel_2021_5143773} or \llava~\citep{liu2024visual} provide transparency, many pretrained datasets remain opaque~\citep{bommasani2021opportunities}, complicating bias and robustness analysis.
Despite their scale, these models are prone to learning spurious correlations~\citep{wang2024sober} and often under-perform in specialized, domain-specific settings~\citep{verma2024beyond, lozano2024mu}. 
Existing solutions, such as fine-tuning~\citep{han2025alignclip}, ensembling~\citep{kar2024brave}, or test-time adaptation~\citep{maharana2024enhancing}, typically require labeled or generic data.
Our work introduces a label-free pipeline to evaluate VLMs under realistic, domain-specific corruptions.

\paragraph{Consistency-Based Robustness}
Consistency of model predictions under input perturbations has been leveraged as a training signal in semi-supervised learning and robustness methods, such as MixMatch~\citep{berthelot2019mixmatch}, FixMatch~\citep{sohn2020fixmatch}, and AugMix~\citep{hendrycks2019augmix}, as well as recent studies linking invariance to generalization~\citep{deng2022strong}. These approaches enforce consistency during training to improve model performance and robustness. In contrast, our work employs prediction consistency as a \emph{post-hoc, label-free robustness indicator} for pretrained VLMs. Rather than enhancing robustness through training, we provide a practical evaluation framework that measures model reliability under realistic domain shifts.

\paragraph{Architectural and Pretraining Robustness}
Prior work has analyzed how model architecture \citep{tu2023closer,tu2025toward} and pretraining data properties~\citep{shi2023effective,nguyen2022quality,fang2022data,mayilvahanan2024search} influence robustness, largely in the context of \textit{ImageNet} and related benchmarks. These studies show, for example, that robustness does not scale monotonically with model size and that data diversity and curation can play a decisive role. In this work, we evaluate whether such trends persist under \emph{domain-specific} corruptions across six specialized real-world datasets, providing evidence that several robustness patterns observed in ImageNet settings also hold in applied domains with distinct imaging characteristics and corruption profiles.

\begin{revblock}
\linelabel{sec:relatedworkLN}
\paragraph{Robustness Benchmarks}
Benchmarks such as ImageNet-C/-P~\citep{hendrycks2019robustness}, ImageNet-R~\citep{hendrycks2021many}, and WILDS~\citep{koh2021wilds} are based on specific, fixed \emph{labeled datasets}.
ImageNet-C/-P pairs ImageNet with a fixed corruption suite, while ImageNet-R and WILDS capture naturally occurring out-of-distribution shifts collected in advance.
They provide reproducible scores that are directly comparable across papers.
In contrast, \deepbench{} is a \emph{framework}: given any dataset supplied by a practitioner, it measures robustness under the shifts relevant to that specific domain, using labels when available or label-free via \lfp{} otherwise.
Consequently, \deepbench{} scores are not comparable across domains in the same way that ImageNet-C scores are across papers; instead, \deepbench{} is intended as a model-selection tool for a given deployment setting.
\end{revblock}

\paragraph{Domain-Specific Evaluations}
Despite recent advances in general robustness methods, specialized application domains such as industrial inspection~\citep{bergmann2019mvtec} or scientific imaging~\citep{verma2024beyond} often present unique distribution shifts that generic techniques fail to capture~\citep{garg2023rlsbench}.
In these contexts, labeled or source data may be scarce or inaccessible~\citep{li2022source}.
Our framework addresses this by enabling realistic, zero-shot robustness assessments without requiring labels, providing practical insights into VLM performance under domain-specific shifts.

\section{\deepbench: A Framework for Domain-Specific Robustness Evaluation}

\subsection{Mathematical Framework and Robustness Metrics}
\label{par:metrics}

Using pretrained models without any fine-tuning is increasingly common, particularly for multimodal systems controlled solely through prompting.
In classical computer vision, one typically considers a pretrained model \( f \) mapping the input space \( \mathcal{X} \) (e.g., images) to an output space \( \mathcal{Y} \) (e.g., a softmax over \( M \) classes with \( \mathcal{Y} = [0,1]^M \)).

In the special case of pretrained contrastive VLMs, \( f \) consists of an image encoder \( \phi_I: \mathcal{X} \rightarrow \mathcal{Z} \) and a text encoder \( \phi_T: \mathcal{Y} \rightarrow \mathcal{Z}\) mapping to a shared embedding space \( \mathcal{Z} \subset \mathbb{R}^d \).
\( f \) then performs prediction via some similarity measure \( \mathrm{sim}: \mathcal{Z} \times \mathcal{Z} \rightarrow \mathbb{R} \) (typically cosine similarity) between the image embedding of a sample \( \bm{x} \) and the embeddings of all possible labels:
\begin{align} \label{eq:y_hat}
f(\bm{x}) = \arg\max_{y \in \mathcal{Y}}\, \mathrm{sim}\Big(\phi_I(\bm{x}), \phi_T(y)\Big) \enspace.
\end{align}
Non-contrastive VLMs considered in our paper return a text output given an image and a prompt specifying the task.
\begin{revblock}
In our case, we map this text onto the label set with a fixed prompt (the decoding and matching procedure is specified in \autoref{par:autoregressive}).
Note that, unlike the contrastive case, this mapping yields a hard, one-hot assignment.
\end{revblock}
Although contrastive and autoregressive VLMs differ in their inference mechanisms, we treat both as functions mapping images to a \rev{predicted class} under a fixed prompt, which enables a coherent robustness comparison across architectures.

An application domain \( \mathcal{D} \subseteq \mathcal{X} \) reflects the conditions under which images are acquired, inducing a domain-specific data distribution \( p(\bm{x}, y \mid \mathcal{D}) \).
In the classical (supervised) evaluation, the overall performance of model \( f \) in \( \mathcal{D} \) is defined using an example-based 0--1 loss function $L$, such as the misclassification error \( L(z, z') = [z \neq z'] \):
\begin{align} \label{eq:perf_classic}
\varepsilon(f, \mathcal{D}) 
&= \mathbb{E}_{\bm{x}, y \sim p(\bm{x}, y \condon \mathcal{D})} \left( L(y, f(\bm{x})) \right).
\end{align}

Since the joint distribution \( p(\bm{x}, y \mid \mathcal{D}) \) is unknown, it is commonly (e.g. \cite{chapelle2000vicinal}) approximated by a test set \( \{ (\bm{x}_i, y_i)\}_{i=1}^{m} \) using Dirac delta functions:
\begin{align}
p(\bm{x}, y \mid \mathcal{D}) &= \frac{1}{m} \sum_{i=1}^{m} \delta(y - y_i)\,\delta(\bm{x} - \bm{x}_i) \enspace.
\end{align}

In contrast, vicinal learning~\citep{vapnik1999nature,vapnik1999overview} replaces the Dirac delta functions with a smoothing function $\mathcal{K}$, which can, for example, consider a smooth region around each test example $\bm{x}_i$:
\begin{align}
p(\bm{x}, y \condon \mathcal{D}) &= \frac{1}{m} \sum\limits_{i=1}^m \delta(y - y_i) \left( \int \mathcal{K}(\bm{x}, \bm{x}_i) \;\mathrm{d}\bm{x} \right) \enspace.
\end{align}

The work of \cite{chapelle2000vicinal} showed that for learning with this scheme and a Gaussian kernel $\mathcal{K}$, classical Tikhonov regularization evolves. 
However, a Gaussian assumption often does not align with complex data, such as images, and it completely ignores additional domain knowledge that might be available.
One type of domain knowledge that is natural to model involves invariant transformations $c(\cdot, \bm{\theta})$ of inputs that do not alter the output.

Therefore, instead of placing a Dirac delta at $\bm{x}_i$, it is more natural to marginalize over all possible transformation parameters $\bm{\theta}$ that do not lead to output changes and then approximate this marginalization with empirical samples of these parameters:
\begin{align}
\mathcal{K}(\bm{x}, \bm{x}_i) 
&= \mathbb{E}_{\bm{\mathbf{\theta}} \sim p(\bm{\theta} \condon \mathcal{D}) } \left(
\delta(\bm{x} - c(\bm{x}_i, \bm{\theta}))
\right)
\approx \frac{1}{K} \sum\limits_{k=1}^K \delta(\bm{x} - c(\bm{x}_i, \bm{\theta}_k)) \enspace,
\end{align}
where $(\bm{\theta}_k)_{k=1}^K$ are sampled from the domain-specific distribution $p(\bm{\theta} \condon \mathcal{D})$. 
Plugging this approximation into our performance measure from \autoref{eq:perf_classic}, we obtain the classical evaluation on a set of augmented test samples:

\begin{align} \label{eq:eps_1}
\varepsilon(f, \mathcal{D}) 
&\approx \frac{1}{mK}\sum_{i=1}^{m}\sum_{k=1}^{K} L(f(c(\bm{x}_i,\bm{\theta}_k)), y_i) 
= \frac{1}{mK}\sum_{i=1}^{m}\sum_{k=1}^{K} [ f(c(\bm{x}_i,\bm{\theta}_k)) \neq y_i ] 
\end{align}

\subsubsection{Extension to Unsupervised Robustness:}
In many real-world applications, ground-truth labels are unavailable. 
In such cases, robustness can be quantified by measuring the consistency of the model's predictions under corruption. 
Instead of using supervised loss \( L \), we consider whether the prediction changes when corruption is applied, i.e., we replace the label \( y \) in \autoref{eq:perf_classic} with the clean prediction of image \( \bm{x} \).
The \emph{label flip probability (LFP)} of the model \( f \) is defined as  
\begin{align} \label{eq:fp}
\mathrm{FP}^f(\bm{x}) &= \mathbb{E}_{\bm{\theta} \sim p(\bm{\theta} \mid \mathcal{D})} \left[ f\big(c(\bm{x}, \bm{\theta})\big) \neq f(\bm{x}) \right] \enspace.
\end{align}

For the special case of contrastive VLMs, this could be transformed into the embedding space and \autoref{eq:y_hat} could be applied.
Then a label flip means that applying corruption \( c(\cdot, \bm{\theta}) \) shifts the image embedding such that there exists a label \( y' \neq f(\bm{x}) \) satisfying:
\begin{align}
\mathrm{sim}(\phi_I(c(\bm{x}, \bm{\theta})), \phi_T(y')) > \mathrm{sim}(\phi_I(c(\bm{x}, \bm{\theta})), \phi_T(f(\bm{x}))) \enspace.
\end{align}

In general, for approximating the expectation from \autoref{eq:fp}, we simply evaluate on the sampled transformation parameters \( (\bm{\theta}_k)_{k=1}^K \):
\begin{align} \label{eq:fp_approx}
\mathrm{FP}^f(\bm{x}) \approx \frac{1}{K} \sum_{k=1}^K [ f\big(c(\bm{x}, \bm{\theta}_k)\big) \neq f(\bm{x}) ] \enspace
\end{align}

and derive a dataset-level flip rate \( \mathrm{FP}^f \) by averaging \autoref{eq:fp_approx} over all test samples.
Finally, we get the \emph{mean flip rate} relative to a baseline model as
\begin{align}
\mathrm{mFR} &= \frac{\mathrm{FP}^f}{\mathrm{FP}^{\mathrm{baseline}}} \enspace.
\end{align}

\subsubsection{Mean and Relative Corruption Error (mCE, rCE)}
When ground-truth labels are available, we start by reporting clean \acc{}: balanced accuracy computed on the unperturbed test set, which-being the macro-average of per-class recall.
Robustness to corruption is then quantified with the mCE and rCE proposed by \citet*{hendrycks2019robustness}.

We consider \( b: \mathcal{X} \rightarrow \mathcal{Y} \) a baseline model and \( \tilde{\epsilon} (f, c, \mathcal{D}) \) the error rate of \(f\) on \(\mathcal{D}\), when corruption \(c\) is applied (averaged over all corresponding configurations).
Let \( \mathcal{C}  \) now be a set of different types of corruptions (i.e., blur, contrast, lightning etc.), then the \emph{mean Corruption Error (mCE)} is defined as
\begin{align}
\mathrm{mCE} &= \frac{1}{\lvert \mathcal{C} \rvert} \sum_{c \in \mathcal{C}} \frac{\tilde{\epsilon}(f, c, \mathcal{D})}{\tilde{\epsilon}(b, c, \mathcal{D})} \enspace.
\end{align}

Let further \( \tilde{\epsilon}(f, \mathcal{D}) \) denote the \emph{clean error rate}, i.e.,\ the proportion of misclassified samples when \(f\) is evaluated on the unperturbed test set \(\mathcal{D}\).
The \emph{relative corruption error} (rCE) is then defined as:

\begin{align}
\mathrm{rCE} &= \frac{1}{\lvert \mathcal{C} \rvert} \sum_{c \in \mathcal{C}} \frac{\tilde{\epsilon}(f, c, \mathcal{D}) - \tilde{\epsilon}(f, \mathcal{D})}{\tilde{\epsilon}(b, c, \mathcal{D}) - \tilde{\epsilon}(b, \mathcal{D})} \enspace.
\end{align}
\subsection{Evaluation Framework}
\deepbench{} systematically evaluates model robustness across specialized domains using a modular architecture that combines automated corruption generation, metric-based evaluation, and interactive result visualization.
At its core, the backend processes high-level domain descriptions and employs an LLM-default is \texttt{GPT-4o}~\citep{openai2023gpt4}-to generate a tailored set of corruptions from a predefined list.
This list, detailed in \ref{appendix:corruption_visuals}, \autoref{tab:corruption_methods}, includes corruption methods like geometric distortions, noise, color shifts, or simulated environmental effects.
To guide the LLM's reasoning, we use structured prompts consisting of a role definition, a domain description, a list of available corruptions with brief explanations, and explicit output format instructions (see~\ref{app:prompts}, \autoref{lst:prompting_example}).
The generated output is parsed into a configuration file that specifies which corruptions to apply and with which parameters.
The overall workflow is shown in \autoref{fig:deepbench_overview}.

Each image in the selected dataset is processed under all defined corruption conditions, and model performance is measured using metrics such as \acc{}, \textbf{AUC} and \lfp{} (see \autoref{par:metrics}).
Results are stored in a \texttt{MongoDB} database and visualized through a browser-based frontend that supports interactive comparisons across models and domains.
The framework is designed for extensibility: researchers can easily add new corruptions and configurations via a simple Python interface, enabling adaptation to emerging robustness challenges with minimal effort.

\subsection{Application Scenarios and Datasets} 
\label{par:applications}

\deepbench{} currently provides six diverse application scenarios, each representing a distinct real-world domain with its own imaging conditions, data distributions, and robustness challenges. 
Further application scenarios can be easily integrated into our open-source framework by specifying a high-level domain description (an example can be found in \ref{app:prompts}, \autoref{lst:prompting_example}), which informs the corruption generation pipeline.
Providing details such as image source, expected variability, and deployment context, an LLM translates it into a tailored set of corruption transformations.

\begin{enumerate}
    \item \texttt{Medical:} 
    We use eight datasets for medical domain identification, including chest X-rays~\citep{wang2017chestx}, hand X-rays for bone age assessment~\citep{halabi2019rsna}, knee X-rays for osteoarthritis diagnosis~\citep{sarhan2024knee}, dental X-rays~\citep{ali2016detection}, ultrasound images for nerve segmentation~\citep{baby2017automatic}, breast ultrasound images~\citep{al2020dataset}, liver fibrosis ultrasound images~\citep{joo2023classification}, and mammography images~\citep{lee2017curated}.
    Each image is labeled according to its medical domain, with 126--999 samples per class.

    \item \texttt{Driving:} 
    The autonomous driving dataset KITTI (Karlsruhe Institute of Technology and Toyota Technological Institute,~\cite{geiger2012we}) consists of hours of traffic scenarios recorded with a variety of sensor modalities, including high-resolution RGB images.
    These images were cropped around non-overlapping object bounding boxes and re-labeled into four categories: \textit{car}, \textit{person}, \textit{tram}, \textit{truck}, with 156--4660 samples per class.

    \item \texttt{Manufacturing:} 
    The MVTec anomaly detection dataset for quality control (MVTec AD,~\cite{bergmann2019mvtec}) is repurposed as a 15-class object classification task over industrial items, with 60--391 samples per class.

    \item \texttt{People:} 
    The Facial Expression Recognition 2013 dataset (FER13,~\cite{goodfellow2013challenges}) contains 35,887 grayscale face images labeled with seven emotion categories, with 751--1093 samples per class.

    \item \texttt{Satellite:} 
    The Aerial Image Dataset (AID,~\cite{xia2017aid}) offers 15 scene categories (e.g., farmland, airport) with 800 high-res RGB images per class from Google Earth.

    \item \texttt{Handheld:} 
    Food-101~\citep{bossard2014food} is a dataset including 101 thousand images across 101 food categories (1,000 per class), showing a range of dishes under varied real-world conditions.
\end{enumerate}

\subsection{Built-In VLMs}
\label{par:models}
\deepbench{} provides built-in support for widely used APIs such as Hugging Face~\citep{wolf2019huggingface} and OpenCLIP~\citep{ilharco_gabriel_2021_5143773}, enabling access to a broad range of pretrained VLMs. 
\rev{In this study, we focus on five large-scale VLMs and their respective variants.}
\begin{revblock}
\linelabel{par:modelsLN}
They were selected against two explicit criteria: (i) coverage of the two dominant inference paradigms, namely contrastive dual-encoder models (\clip{}, \siglip{}, \alignmodel{}) and autoregressive decoder models (\llava{}, \gemma{}); and (ii) public availability and adoption as off-the-shelf backbones.
Within the contrastive family we additionally vary architecture and pretraining corpus systematically (\autoref{sec:evalarchitecture}, \autoref{sec:evaltrainingdata}), so that the comparison can isolates individual design choices.

Five models per domain is sufficient to distinguish clearly robust from clearly non-robust behaviour, and the paired analysis in \autoref{sec:evalmodels} confirms that the reported orderings are statistically supported, but it is too few to characterise how robustness scales with parameter count, and rank statistics computed over five points have correspondingly low power (\autoref{sec:evalcorrelation}).
We therefore make no claim that the specific ranking observed here transfers to substantially larger or more recent models.
But the framework is model-agnostic, requiring only an image-to-label mapping, and adding a model requires either a configuration entry or a small interface implementation.

All images are rescaled to a fixed square input resolution before being passed to the model processor, using area interpolation and without preserving the aspect ratio.
This resolution is $224\times224$ pixels for \clip{}, \siglip{}, \alignmodel{} and \llava{}, and $512\times512$ for \gemma{}; the only exception is \texttt{ViT-L/14@336} in \autoref{sec:evalarchitecture}, which uses $336\times336$.
\end{revblock}

New models can be added via two mechanisms: (1) specifying the model name in the configuration file for API-based loading, or (2) implementing a lightweight Python interface for custom architectures.

\begin{revblock}
\paragraph{Evaluation protocol for autoregressive VLMs}
\label{par:autoregressive}
\linelabel{par:autoregressiveLN}
Because \llava{} and \gemma{} emit free-form text, we fix the following decoding and matching protocol.
Each image is presented with a single, fixed prompt consisting of a system message assigning the role of an image classifier and a user message listing the candidate labels; the only part that varies across domains is the label list itself (see \ref{app:prompts}, \autoref{lst:prompting_llava}).

The generated string is then mapped to a class by normalized edit distance.
Let \( s \) be the lower-cased generation and \( \ell_y \) the lower-cased name of class \( y \); we compute the Levenshtein distance normalized by the longer of the two strings,
\begin{align}
d(s, y) = \frac{\mathrm{lev}(s, \ell_y)}{\max(\lvert s \rvert, \lvert \ell_y \rvert)} \enspace,
\end{align}
and predict \( \hat{y} = \arg\min_{y} d(s,y) \), provided \( d(s,\hat{y}) \le \tau \) with \( \tau = 0.3 \).
We set \(\tau = 0.3\), requiring at least \(70\%\) character-level similarity and thereby allowing minor variations in the generated label while rejecting substantially unrelated responses; this threshold is also consistent with normalized edit-distance tolerances used in prior text-recognition evaluation~\citep{godil2017text}.
If no label falls within \( \tau \) (i.e.\ the model produced an answer that does not resemble any candidate) the sample is counted as a wrong prediction.
The resulting assignment is one-hot and not score-based as for the contrastive models.
\end{revblock}

\begin{enumerate}
    \item \textbf{\clip}~\citep{radford2021learning}, developed by \texttt{OpenAI}, is a contrastive model trained on 400M image-text pairs using separate Transformer encoders for vision and text.
    It aligns both modalities in a shared embedding space for zero-shot classification.

    \item \textbf{\siglip}~\citep{zhai2023sigmoid}, developed by Google Research, builds on \clip{} but replaces the softmax loss with a sigmoid-based variant, improving performance in multi-label settings.

    \item \textbf{\alignmodel}~\citep{jia2021scaling}, developed by Google Brain, trains an EfficientNet image encoder and a BERT text encoder with a contrastive loss on more than one billion noisy image-text pairs, emphasizing scale and weak supervision.

    \item \textbf{\llava}~\citep{liu2024visual} is an autoregressive VLM that integrates \clip{} visual features with a Vicuna language model.
    It generates open-ended text given combined image-text inputs. For this study, we constrain it to closed-set classification using a fixed prompt (\ref{app:prompts}, \autoref{lst:prompting_llava}).

    \item \textbf{\gemma}~\citep{team2025gemma} is an autoregressive VLM developed by Google, using \siglip{} as the image encoder.
    It processes image tokens alongside text in a unified Transformer architecture.
    We use the instruction-tuned variant and the same classification prompt as for \llava.
\end{enumerate}

\section{Experiments}

\noindent
This study is structured around eight key research questions:
\begin{enumerate}
    \item Can LLMs generate consistent and context-aware corruption strategies? \\
    \autoref{sec:evalspec}: Yes, LLMs generate reliable domain-specific corruptions.
    
    \item How robust are foundation VLMs to domain-specific corruptions? \\
    \autoref{sec:evalmodels}: \clip{} is most robust, followed by \gemma{}.
    
    \item Is domain-specific fine-tuning beneficial for robustness? \\
    \autoref{sec:evalfinetune}: Domain specialization provides no consistent robustness benefit and can increase corruption sensitivity or reduce coverage of the broader target domain.

    \item \rev{How do adaptation and efficient model variants affect robustness?} \\
    \autoref{sec:evaladaptcompress}: \rev{Training-free few-shot adaptation improves both clean accuracy and robustness, while efficient distilled models show strongly domain-dependent robustness.}
    
    \item How does model architecture affect robustness? \\
    \autoref{sec:evalarchitecture}: \rev{Larger ViTs with higher resolution win; patch size has mixed, task-dependent impact.}
    
    \item How does pretraining data influence robustness? \\
    \autoref{sec:evaltrainingdata}: Curated/semantically aligned data outperform web-scale corpora; the \texttt{OpenAI} baseline performs almost always worst.
    
    \item \rev{Can robustness be evaluated without labeled data?} \\
    \autoref{sec:evalcorrelation}: \rev{Largely yes: the label-flip rate tracks accuracy and separates robust from non-robust models, and we show where it fails.}

    \item \rev{Are the selected corruptions predictive of a real domain shift?} \\
    \autoref{sec:evalrealshift}: \rev{Yes, evaluated on real day-to-night imagery.}
    
\end{enumerate}

\subsection{Can LLMs Generate Consistent and Context-Aware Corruption Strategies?}
\label{sec:evalspec}

\paragraph{Answer}
Across a broad set of open- and closed-source LLMs, corruption strategies remain largely consistent and domain-appropriate.
Several models across different sizes and architectures produce fully plausible selections, while others show occasional deviations.
Overall, the behavior is stable, with consistency depending more on model design than on parameter scale.
Among these models, \texttt{GPT-4o} provides fully consistent selections and is therefore used as the reference model for downstream robustness experiments.

\paragraph{Experimental Setup}
We evaluated corruption-selection behavior across eleven LLMs:
\begin{itemize}[noitemsep,leftmargin=1.5em]
\raggedright
    \item \textbf{Closed-source:}\\
        \texttt{GPT-4o}, \texttt{GPT-4o-mini}\citep{openai2023gpt4}

    \item \textbf{Open-source (large):}\\
        \texttt{GPT-OSS-120B}\citep{agarwal2025gpt},
        \texttt{Qwen2.5-110B}\citep{qwen2024qwen2},
        \texttt{Llama-3.3-70B}\citep{dubey2024llama},
        \texttt{DeepSeek-R1-70B}\citep{guo2025deepseek}

    \item \textbf{Open-source (medium/small):}\\
        \texttt{Gemma-3-27B}\citep{team2025gemma},
        \texttt{Llama-4-Scout-17B}\citep{meta2025llama4},
        \texttt{Phi-4-14B}\citep{abouelenin2025phi},
        \texttt{Qwen2.5-8B}\citep{bai2025qwen2},
        \texttt{Mistral-8×7B}\citep{mistral2023mixtral}
\end{itemize}

To quantify the semantic plausibility of model outputs, we constructed a domain-specific \emph{whitelist} and \emph{blacklist} encoding expert prior knowledge about clearly appropriate (whitelist) and clearly implausible (blacklist) corruptions.  
These lists serve as an operational criterion for assessing whether the models’ selections align with basic domain constraints.

For each of the six application domains, every model produced 10 sampling runs using different random seeds and its default sampling temperature, when available.
The final corruption set for each model/domain was obtained by averaging over these runs.  

\paragraph{Results}

\begin{table}[!ht]
\centering
\captionsetup{skip=-10pt}
\caption{Whitelist and blacklist violations across all models and domains, based on the mean corruption selections over 10 sampling runs per model. Values indicate how often a violation-triggering corruption was selected. Only violated rules are shown; full rule sets are provided in \autoref{tab:corruption_whitelist_blacklist}.}
\label{tab:model_violations_combined}
\tiny
\begin{tabular}{
    p{1.4cm}  
    p{1.1cm}  
    p{2.4cm}  
    *{11}{p{0.25cm}}  
}
Use Case & List & Augmentation & \rotatebox{45}{gpt-4o} & \rotatebox{45}{gpt-4o-mini} & \rotatebox{45}{gpt-oss (120b)} & \rotatebox{45}{deepseek-r1 (70b)} & \rotatebox{45}{gemma3 (27b)} & \rotatebox{45}{llama3.3 (70b)} & \rotatebox{45}{llama-4-scout (17b)} & \rotatebox{45}{mistral (8x7b)} & \rotatebox{45}{phi4 (14b)} & \rotatebox{45}{qwen3 (8b)} & \rotatebox{45}{qwen (110b)} \\
\midrule
\multirow{4}{*}{Driving}
    & Blacklist
    & VerticalFlip & - & - & - & 6 & - & - & - & - & - & - & 7 \\
\cmidrule(lr){2-14}
    & \multirow{3}{*}{Whitelist}
    & Brightness & - & 4 & - & - & - & - & - & - & - & - & - \\
    & & Contrast & - & - & - & - & - & - & - & 3 & - & - & - \\
    & & Rain & - & - & - & - & - & - & - & - & - & - & - \\
\midrule

\multirow{3}{*}{Manufact.}
    & \multirow{2}{*}{Blacklist}
    & Clouds & - & 7 & 5 & 6 & - & - & - & 10 & - & 10 & - \\
    & & Rain & - & 9 & 8 & 9 & - & - & - & 10 & - & 10 & - \\
\cmidrule(lr){2-14}
    & Whitelist
    & Contrast & - & - & - & - & - & - & - & 4 & - & - & - \\
\midrule

\multirow{2}{*}{Medical}
    & \multirow{2}{*}{Blacklist}
    & Clouds & - & - & - & 7 & - & - & - & 10 & - & 7 & - \\
    & & Rain & - & - & - & 7 & - & - & - & 10 & - & - & - \\
\midrule

\multirow{5}{*}{People}
    & \multirow{2}{*}{Blacklist}
    & Clouds & - & - & - & - & - & - & - & 10 & - & - & - \\
    & & VerticalFlip & - & - & - & - & - & - & - & - & - & - & 8 \\
\cmidrule(lr){2-14}
    & \multirow{3}{*}{Whitelist}
    & HorizontalFlip & - & - & - & - & - & - & - & 3 & - & - & - \\
    & & MotionBlur & - & - & - & - & - & - & - & - & 2 & - & - \\
    & & Perspective & - & 3 & - & - & - & - & - & - & - & - & - \\
\midrule

\multirow{2}{*}{Satellite}
    & \multirow{2}{*}{Whitelist}
    & Contrast & - & - & - & - & - & - & - & 3 & - & - & - \\
    & & HorizontalFlip & - & - & - & - & 4 & - & - & 2 & - & - & - \\
\midrule
\multicolumn{3}{l}{\textbf{Total violations}} & \multirow{2}{*}{\textbf{0}} & \multirow{2}{*}{4} & \multirow{2}{*}{2} & \multirow{2}{*}{5} & \multirow{2}{*}{1} & \multirow{2}{*}{\textbf{0}} & \multirow{2}{*}{\textbf{0}} & \multirow{2}{*}{10} & \multirow{2}{*}{1} & \multirow{2}{*}{3} & \multirow{2}{*}{2} \\
\multicolumn{3}{l}{using majority vote over sampling runs} & & & & & & & &  &  &  &  \\
\bottomrule
\end{tabular}
\end{table}

\autoref{tab:model_violations_combined} summarizes all whitelist and blacklist violations across the evaluated models.  
Only violated rules are shown; the full whitelist/blacklist specification is provided in \ref{app:corruption_explanations}.  
Each entry reports how often a model selected an implausible corruption (blacklist) or failed to consistently select an expected one (whitelist) under the averaging procedure.  
The bottom row list the number of violations per model after using majority vote over sampling runs.

\texttt{GPT-4o}, \texttt{Llama-3.3-70B}, and the compact \texttt{Llama-4-Scout-17B} exhibit no violations, demonstrating fully domain-consistent behavior.
Performance, however, does not correlate with scale: some large models (e.g., \texttt{DeepSeek\allowbreak -R1\allowbreak -70B}) show more violations than mid-size models such as \texttt{Gemma-3-27B} or \texttt{Phi-4-14B}.  
The mixture-of-experts \texttt{Mistral-8×7B} model shows the highest number of violations.
Based on these results, we use \texttt{GPT-4o} as the reference model for constructing corruption sets in the downstream robustness experiments.  
\autoref{fig:corruption_selection} visualizes its selection frequencies across the six domains, illustrating the high run-to-run stability that motivates this choice.

\begin{figure}[tbp]
    \centering
    \includegraphics[width=0.95\textwidth]{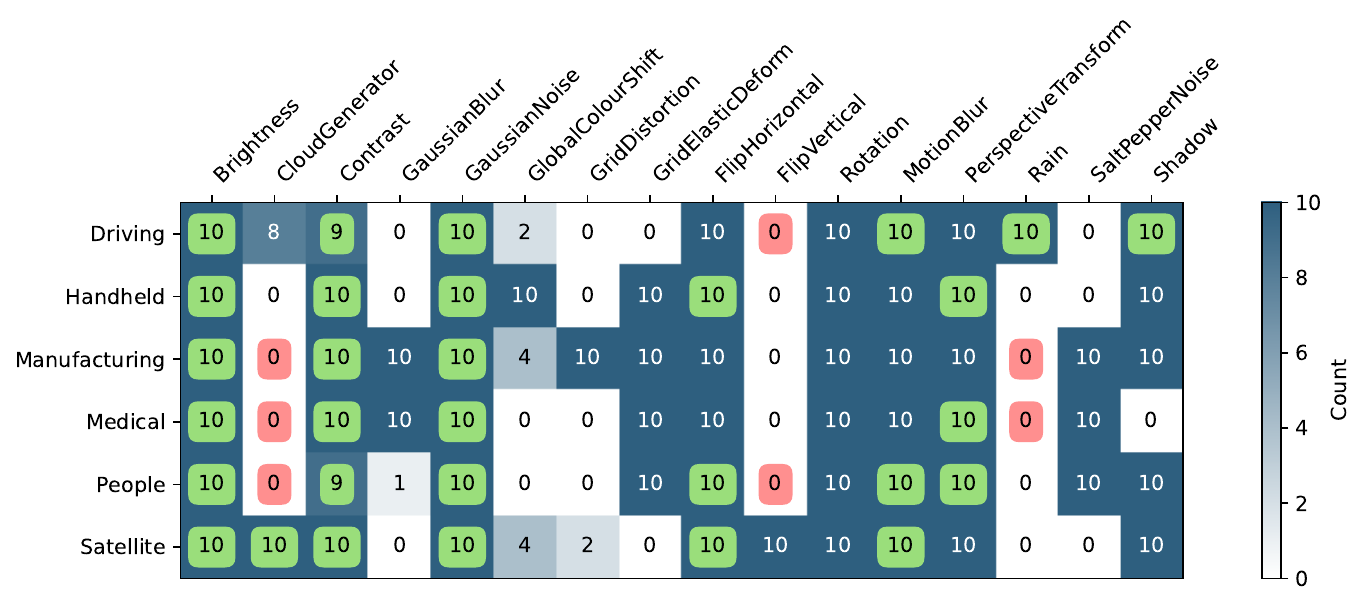}
    \caption[Corruption selection frequencies per application]{Heatmap of corruption selection frequencies for \texttt{GPT-4o}, showing how often each corruption was chosen across 10 independent runs in each domain. This model is used as the reference for downstream robustness experiments due to its fully consistent, domain-appropriate selections. As a sanity check, we defined a simple \emph{whitelist} of obviously relevant corruptions and a \emph{blacklist} of clearly implausible ones for every domain. \colorbox{customgreen}{Green} cells denote whitelist entries, whereas \colorbox{customred}{red} cells indicate blacklist entries. The complete whitelist/blacklist definitions are provided in \autoref{tab:corruption_whitelist_blacklist}.}
    \label{fig:corruption_selection}
\end{figure}

\paragraph{Summary}
The comprehensive analysis shows that several models across different sizes and architectures behave consistently, producing corruption sets that align well with domain constraints.  
Performance does not follow a simple trend with model scale: some large models exhibit more violations than smaller ones, while others remain fully consistent.  
Overall, the results indicate that LLM-driven corruption design is robust across diverse model families, with variability arising more from architectural and training differences than from parameter count alone.

\begin{revblock}
\paragraph{Sensitivity to the corruption-selecting LLM}
\label{par:llmsensitivity}
\linelabel{par:llmsensitivityLN}
The results above concern the plausibility of each LLM's corruption selection.
A separate question is whether the downstream VLM robustness ranking depends on which LLM produced the corruption set.
To test this, we re-run all five VLMs of \autoref{sec:evalmodels} (\clip{}, \siglip{}, \alignmodel{}, \llava{}, \gemma{}) under the corruption sets selected by a second reference LLM, \texttt{Llama-3.3-70B}, across the six domains.
It is chosen because it is one of the models that produced fully plausible, zero-violation selections (\autoref{tab:model_violations_combined}) and therefore represents a realistic alternative to \texttt{GPT-4o}.
The two LLMs agree on the majority of corruptions but differ in several per-domain choices, so this is a genuine perturbation of the corruption set.
We then compare the VLM robustness ranking (by \mce{}) obtained under each LLM, per domain, using Spearman rank correlation.

\autoref{tab:llm_sensitivity} reports, for each model and domain, its rank under \texttt{GPT-4o}-selected corruptions next to its rank under \texttt{Llama-3.3-70B}-selected corruptions.
Across all six domains, the ranking is unchanged ($\rho = 1.00$) in five of them, and the underlying \mce{} values agree closely overall (Pearson $r = 0.994$ across all 30 model-domain cells, with a maximum difference of $0.58$).
The exception is \texttt{Manufacturing}, where \siglip{} and \alignmodel{} are separated by less than $0.005$ \mce{} under both corruption sets ($1.158$ vs.\ $1.162$ under \texttt{GPT-4o}; $1.213$ vs.\ $1.209$ under \texttt{Llama-3.3-70B}) and their order flips between the two LLMs, a near-exact tie rather than a genuine ranking disagreement.
The downstream robustness ranking is therefore insensitive to which LLM selects the corruptions, consistent with the near-tie sensitivity documented for \lfp{} in \autoref{sec:evalcorrelation}.

\linelabel{tab:llm_sensitivityLN}
\begin{table}[tb]
\centering
\scriptsize
\caption[Sensitivity of the robustness ranking to the corruption-selecting LLM]{Per-domain \mce{} ranks of the five VLMs (1 = most robust), with models ordered from left to right by their \texttt{Driving} rank. For each model, the left rank is obtained using corruptions selected by \texttt{GPT-4o}, and the right rank using corruptions selected by \texttt{Llama-3.3-70B}. The final column reports the Spearman rank correlation between the two model rankings for each domain.}
\label{tab:llm_sensitivity}
\begin{tabular}{lccccccccccc}
\toprule
Domain & \multicolumn{2}{c}{LLaVA} & \multicolumn{2}{c}{Gemma} & \multicolumn{2}{c}{CLIP} & \multicolumn{2}{c}{ALIGN} & \multicolumn{2}{c}{SigLIP} & $\rho$ \\
\midrule
Driving & \multicolumn{1}{@{\hspace{4pt}}|@{\hspace{4pt}}c}{1} & 1 & \multicolumn{1}{@{\hspace{4pt}}|@{\hspace{4pt}}c}{2} & 2 & \multicolumn{1}{@{\hspace{4pt}}|@{\hspace{4pt}}c}{3} & 3 & \multicolumn{1}{@{\hspace{4pt}}|@{\hspace{4pt}}c}{4} & 4 & \multicolumn{1}{@{\hspace{4pt}}|@{\hspace{4pt}}c}{5} & 5 & \multicolumn{1}{@{\hspace{4pt}}|@{\hspace{4pt}}c}{$+1.00$} \\
Handheld & \multicolumn{1}{@{\hspace{4pt}}|@{\hspace{4pt}}c}{5} & 5 & \multicolumn{1}{@{\hspace{4pt}}|@{\hspace{4pt}}c}{2} & 2 & \multicolumn{1}{@{\hspace{4pt}}|@{\hspace{4pt}}c}{1} & 1 & \multicolumn{1}{@{\hspace{4pt}}|@{\hspace{4pt}}c}{3} & 3 & \multicolumn{1}{@{\hspace{4pt}}|@{\hspace{4pt}}c}{4} & 4 & \multicolumn{1}{@{\hspace{4pt}}|@{\hspace{4pt}}c}{$+1.00$} \\
Manufacturing & \multicolumn{1}{@{\hspace{4pt}}|@{\hspace{4pt}}c}{3} & 3 & \multicolumn{1}{@{\hspace{4pt}}|@{\hspace{4pt}}c}{1} & 1 & \multicolumn{1}{@{\hspace{4pt}}|@{\hspace{4pt}}c}{2} & 2 & \multicolumn{1}{@{\hspace{4pt}}|@{\hspace{4pt}}c}{5} & 4 & \multicolumn{1}{@{\hspace{4pt}}|@{\hspace{4pt}}c}{4} & 5 & \multicolumn{1}{@{\hspace{4pt}}|@{\hspace{4pt}}c}{$+0.90$} \\
Medical & \multicolumn{1}{@{\hspace{4pt}}|@{\hspace{4pt}}c}{4} & 4 & \multicolumn{1}{@{\hspace{4pt}}|@{\hspace{4pt}}c}{2} & 2 & \multicolumn{1}{@{\hspace{4pt}}|@{\hspace{4pt}}c}{1} & 1 & \multicolumn{1}{@{\hspace{4pt}}|@{\hspace{4pt}}c}{3} & 3 & \multicolumn{1}{@{\hspace{4pt}}|@{\hspace{4pt}}c}{5} & 5 & \multicolumn{1}{@{\hspace{4pt}}|@{\hspace{4pt}}c}{$+1.00$} \\
People & \multicolumn{1}{@{\hspace{4pt}}|@{\hspace{4pt}}c}{1} & 1 & \multicolumn{1}{@{\hspace{4pt}}|@{\hspace{4pt}}c}{2} & 2 & \multicolumn{1}{@{\hspace{4pt}}|@{\hspace{4pt}}c}{3} & 3 & \multicolumn{1}{@{\hspace{4pt}}|@{\hspace{4pt}}c}{5} & 5 & \multicolumn{1}{@{\hspace{4pt}}|@{\hspace{4pt}}c}{4} & 4 & \multicolumn{1}{@{\hspace{4pt}}|@{\hspace{4pt}}c}{$+1.00$} \\
Satellite & \multicolumn{1}{@{\hspace{4pt}}|@{\hspace{4pt}}c}{3} & 3 & \multicolumn{1}{@{\hspace{4pt}}|@{\hspace{4pt}}c}{2} & 2 & \multicolumn{1}{@{\hspace{4pt}}|@{\hspace{4pt}}c}{1} & 1 & \multicolumn{1}{@{\hspace{4pt}}|@{\hspace{4pt}}c}{4} & 4 & \multicolumn{1}{@{\hspace{4pt}}|@{\hspace{4pt}}c}{5} & 5 & \multicolumn{1}{@{\hspace{4pt}}|@{\hspace{4pt}}c}{$+1.00$} \\
\bottomrule
\end{tabular}

\end{table}
\end{revblock}

\subsection{How Robust Are Foundation VLMs to Domain-Specific Corruptions?}
\label{sec:evalmodels}
\paragraph{Answer}
No single VLM is universally robust.
\clip{} exhibits the strongest average corruption robustness, \gemma{} follows closely, and \llava{} achieves the lowest flip rate.
Performance still varies substantially across domains and corruption types, underscoring the importance of domain-specific evaluation.
\\

\paragraph{Experimental Setup}
We evaluate five pretrained VLMs from \autoref{par:models} (\clip, \siglip, \alignmodel, \llava, and \gemma) in a zero-shot setting across the six real-world application domains from \autoref{par:applications}.
Each model is subjected to its respective domain-specific corruption set (see \autoref{sec:evalspec}) at multiple intensity levels. 
\autoref{tab:experiments_main_condensed} shows condensed results on \acc{} and \mce{}, relative to \clip{} as baseline, for all applications.
Additionally, we report \rce{} and \mfr{} (see \autoref{par:metrics}), in \autoref{tab:foundation_vlm_metrics} of \ref{app:foundation_vlm_metrics}.

\paragraph{Results}
Overall, \clip{} delivers the most consistent performance under corruption, \gemma{} follows closely, \siglip{} and \alignmodel{} show the greatest vulnerability, and \llava{} stands out with the lowest flip rate.
\gemma{} also achieves the highest overall clean \acc{} (0.85).
\autoref{fig:robustness_autonomous} presents a representative example for \texttt{Driving}; per-domain results for all six scenarios are provided in \ref{app:robustness_plots}.

\begin{revblock}
\linelabel{sec:evalmodelsLN}
To quantify uncertainty we report 95\% bootstrap confidence intervals (over test images) for every clean \acc{} and \mce{} value in \autoref{tab:main_ci} of \ref{app:foundation_vlm_metrics}.
Because every model is scored on the same images, we also test the best model's lead with a paired bootstrap of its gap to each competitor.
By \mce{}, that lead is significant in all six domains.
For clean \acc{}, three of the ``highest-accuracy'' leads fall within sampling noise and should be read as ties: \gemma{} versus \clip{} on \texttt{Satellite} ($\Delta = [-0.02, +0.03]$), and \llava{} versus \gemma{} on \texttt{Driving} ($[-0.01, +0.03]$) and on \texttt{People} ($[0.00, +0.08]$); the remaining orderings are significant at the 95\% level.

\rce{}, reported in full in \autoref{tab:foundation_vlm_metrics}, should be read with care: its denominator, the baseline's corruption error above its clean error $\tilde{\epsilon}(b, c, \mathcal{D}) - \tilde{\epsilon}(b, \mathcal{D})$ (\autoref{par:metrics}), approaches zero wherever the baseline degrades little, which inflates the ratio.
The large \rce{} values, between $7$ and $15$, therefore occur precisely in the most baseline-stable domains (\texttt{Satellite}, \texttt{Driving}, \texttt{People}) and should not be read as large absolute robustness differences; we lead with \mce{} for this reason.
\end{revblock}

\linelabel{tab:experiments_main_condensedLN}
\begin{table}[tb]
\centering
\scriptsize
\caption[Robustness metrics for five VLMs]{Clean balanced accuracy and mean corruption error relative to \texttt{CLIP (ViT-L/14)} across six application domains.}
\label{tab:experiments_main_condensed}
\begin{tabular}{p{0.23\textwidth}|>{\centering\arraybackslash}p{0.09\textwidth}>{\centering\arraybackslash}p{0.09\textwidth}|>{\centering\arraybackslash}p{0.09\textwidth}>{\centering\arraybackslash}p{0.09\textwidth}|>{\centering\arraybackslash}p{0.09\textwidth}>{\centering\arraybackslash}p{0.09\textwidth}}
\toprule
 & \multicolumn{2}{c}{\texttt{Driving}} & \multicolumn{2}{|c}{\texttt{Handheld}} & \multicolumn{2}{|c}{\texttt{Manufacturing}} \\
Model & Acc\,$\uparrow$ & mCE\,$\downarrow$ & Acc\,$\uparrow$ & mCE\,$\downarrow$ & Acc\,$\uparrow$ & mCE\,$\downarrow$ \\
\midrule
ALIGN (B) & 0.86 & 1.05 & 0.65 & 1.91 & 0.80 & 1.16 \\
CLIP (ViT-L/14) & 0.74 & 1.00 & \textbf{0.85} & \textbf{1.00} & 0.80 & 1.00 \\
GEMMA 3-4B & 0.92 & 0.61 & 0.80 & 1.30 & \textbf{0.91} & \textbf{0.74} \\
LLAVA-1.6 7B & \textbf{0.93} & \textbf{0.54} & 0.38 & 2.51 & 0.81 & 1.03 \\
SigLip (B/16) & 0.80 & 1.09 & 0.53 & 2.17 & 0.71 & 1.16 \\
\midrule
 & \multicolumn{2}{c}{\texttt{Medical}} & \multicolumn{2}{|c}{\texttt{People}} & \multicolumn{2}{|c}{\texttt{Satellite}} \\
Model & Acc\,$\uparrow$ & mCE\,$\downarrow$ & Acc\,$\uparrow$ & mCE\,$\downarrow$ & Acc\,$\uparrow$ & mCE\,$\downarrow$ \\
\midrule
ALIGN (B) & 0.71 & 2.64 & 0.65 & 1.20 & 0.75 & 1.75 \\
CLIP (ViT-L/14) & \textbf{0.97} & \textbf{1.00} & 0.60 & 1.00 & 0.85 & \textbf{1.00} \\
GEMMA 3-4B & 0.88 & 1.48 & 0.74 & 0.91 & \textbf{0.86} & 1.22 \\
LLAVA-1.6 7B & 0.62 & 3.19 & \textbf{0.78} & \textbf{0.66} & 0.82 & 1.36 \\
SigLip (B/16) & 0.59 & 3.42 & 0.58 & 1.14 & 0.76 & 1.77 \\
\bottomrule
\end{tabular}

\end{table}

\begin{figure}[t]
    \centering
    \includegraphics[width=\textwidth]{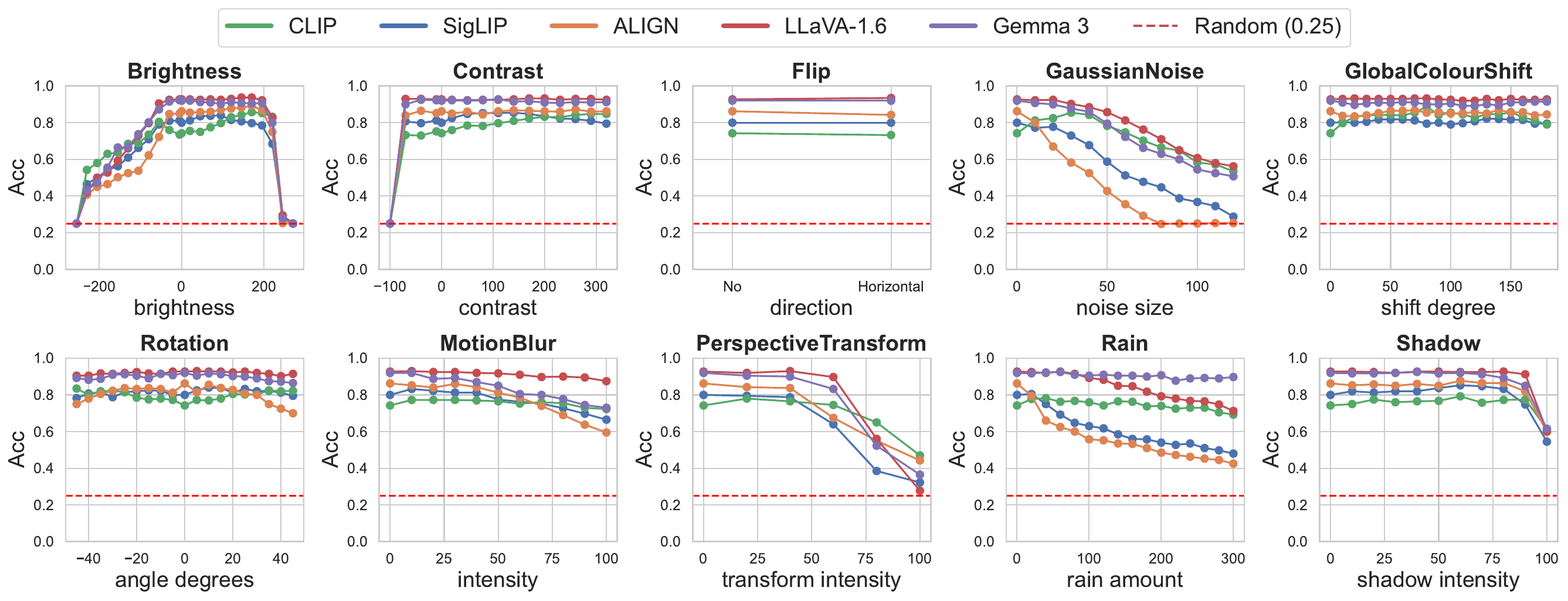}
    \caption[Robustness metrics for \texttt{Driving}]{Balanced accuracy under corruption for the \texttt{Driving}.}
    \label{fig:robustness_autonomous}
\end{figure}

\texttt{Driving:}
Across geometric, photometric, and weather-induced corruptions, \llava{} and \gemma{} demonstrate the highest overall robustness.
\siglip{} performs well under extreme perspective shifts but is more sensitive to noise.
\clip{} is competitive at moderate distortion levels but declines under strong Gaussian noise or simulated rain.
\alignmodel{} consistently underperforms relative to the other models.
(\autoref{fig:robustness_autonomous})

\texttt{Manufacturing:}
\gemma{} achieves the highest \acc{} and exhibits the strongest robustness across most corruption types.
\clip{} follows closely, maintaining solid performance but showing slightly greater degradation under severe corruptions.
\siglip{}, \alignmodel{}, and \llava{} experience sharper declines in \acc{}, particularly for high-intensity noise and perspective transformations.
(\autoref{fig:robustness_manufacturing})

\texttt{Medical:}
\clip{} achieves the highest clean \acc{} and exhibits the strongest robustness across most corruption types, maintaining stable performance even under severe photometric and geometric distortions.
\gemma{} performs consistently well and occasionally rivals \clip{} at higher corruption intensities, but does not surpass it in overall robustness.
\llava{} and \alignmodel{} show moderate resilience, while \siglip{} performs the weakest under both clean and corrupted conditions.
(\autoref{fig:robustness_medical})

\texttt{People:}
\llava{} consistently achieves the highest robustness, with \gemma{} close behind. \clip{} trails but still performs better than \alignmodel{} and \siglip{}.
All models show degradation under strong noise and geometric distortions, but \llava{} is the most resilient.
(\autoref{fig:robustness_people})

\texttt{Satellite:}
\gemma{} achieves the highest clean \acc{} and maintains competitive robustness across a range of corruptions, especially under strong noise and environmental effects like cloud occlusion.
\clip{} matches \gemma{} in terms of \mce{} but lags slightly in clean \acc{}. \llava{} follows closely at moderate distortion levels, while \siglip{} and \alignmodel{} exhibit the weakest performance under heavy corruption.
(\autoref{fig:robustness_satellite})

\texttt{Handheld:}
\clip{} again proves most robust, particularly under brightness/contrast shifts and geometric distortions.
\alignmodel{} ranks in the middle, while \siglip{} exhibits the largest drop in performance under heavy noise and structural corruption.
(\autoref{fig:robustness_handheld})
\subsection{Is Domain-Specific Fine-Tuning Beneficial for Robustness?}
\label{sec:evalfinetune}
\paragraph{Answer}
\rev{Domain specialization provides no consistent robustness benefit and can trade improved clean in-domain performance for increased corruption sensitivity.}
\\

\paragraph{Experimental Setup}
To evaluate whether robustness improves through domain-specific fine-tuning, we compare general-purpose VLMs against specialized variants in two representative domains: \texttt{Medical} and \texttt{Satellite}.
These domains were selected due to the availability of widely used, publicly accessible fine-tuned models.

For \texttt{Medical}, we assess three specialized VLMs, \texttt{PubMedCLIP}~\citep{eslami2023pubmedclip}, \texttt{BiomedCLIP}~\citep{zhang2023biomedclip}, and \texttt{XrayCLIP}~\citep{chen2024chexagent}, which were trained or fine-tuned on medical datasets including \texttt{ROCO}~\citep{ruckert2024rocov2}, \texttt{PMC-OA}~\citep{lin2023pmc}, \texttt{CheXpert}~\citep{irvin2019chexpert}, and \texttt{MIMIC-CXR}~\citep{johnson2019mimic}.
For \texttt{Satellite}, \texttt{RSICD-CLIP}, a fine-tuned variant of \clip{} trained on \texttt{RSICD}~\citep{lu2017exploring}, \texttt{UCM}~\citep{yang2010bag}, and \texttt{Sydney}~\citep{zhou2022self} is used.

All models are evaluated on their respective corruption sets (see \autoref{sec:evalspec}), and robustness is quantified using \mce{}, \rce{}, and \mfr{}.
\linelabel{sec:evalfinetuneLN}\rev{Each specialised model is evaluated only in the domain it was built for.
The results are reported in \autoref{tab:finetuned_medical} and \autoref{tab:finetuned_satellite}.
Alongside the baseline-relative metrics we report the \emph{absolute} corruption error \textbf{CE}, i.e.\ the mean error rate over all corrupted samples.
CE is included because \rce{} is ill-conditioned whenever the baseline itself degrades little: its denominator is the baseline's corruption error \emph{above} its clean error, $\tilde{\epsilon}(b, c, \mathcal{D}) - \tilde{\epsilon}(b, \mathcal{D})$, which approaches zero in such cases and inflates the ratio without a corresponding change in absolute performance.
All relative values are reported with respect to a \clip{} \texttt{ViT-L/14} baseline.}

\linelabel{tab:finetuned_medicalLN}
\begin{table}[tb]
\centering
\ifhighlight\color{red}\fi
\scriptsize
\caption[Robustness metrics for medical domain-specific models]{\ifhighlight\color{red}\fi Clean balanced accuracy, absolute corruption error and relative robustness metrics for the medical domain-specific models. \mce{}, \rce{} and \mfr{} are relative to the \clip{} baseline.}
\label{tab:finetuned_medical}
\begin{tabular}{lccccc}
\toprule
Model & Acc\,$\uparrow$ & CE\,$\downarrow$ & mCE\,$\downarrow$ & rCE\,$\downarrow$ & mFR\,$\downarrow$ \\
\midrule
CLIP (baseline) & \textbf{0.97} & \textbf{0.28} & \textbf{1.00} & 1.00 & \textbf{1.00} \\
BiomedCLIP & \textbf{0.97} & 0.30 & 1.03 & 1.06 & 1.05 \\
PubmedCLIP & 0.92 & 0.34 & 1.40 & 1.37 & 1.15 \\
XrayCLIP & 0.40 & 0.69 & 4.48 & \textbf{0.51} & 2.91 \\
\bottomrule
\end{tabular}

\end{table}

\linelabel{tab:finetuned_satelliteLN}
\begin{table}[tb]
\centering
\ifhighlight\color{red}\fi
\scriptsize
\caption[Robustness metrics for the satellite domain-specific model]{\ifhighlight\color{red}\fi Clean balanced accuracy, absolute corruption error and relative robustness metrics for the satellite domain-specific model. \mce{}, \rce{} and \mfr{} are relative to the \clip{} baseline.}
\label{tab:finetuned_satellite}
\begin{tabular}{lccccc}
\toprule
Model & Acc\,$\uparrow$ & CE\,$\downarrow$ & mCE\,$\downarrow$ & rCE\,$\downarrow$ & mFR\,$\downarrow$ \\
\midrule
CLIP (baseline) & 0.85 & \textbf{0.33} & \textbf{1.00} & \textbf{1.00} & \textbf{1.00} \\
CLIP-RSICD & \textbf{0.91} & 0.36 & 1.11 & 22.15 & 1.14 \\
\bottomrule
\end{tabular}

\end{table}

\paragraph{Results}
For \texttt{Medical}, \texttt{BiomedCLIP} matches the clean \acc{} of the \clip{} baseline (0.97) and shows only a slight increase in corruption errors (\mce{}, \rce{}, \mfr{} $< 1.1$).
\texttt{PubMedCLIP} attains lower clean \acc{} (0.92) with higher \mce{} (1.40).
\texttt{XrayCLIP}, while exhibiting a low \rce{} (0.51), suffers from very low clean \acc{} (0.40) and high \mce{} (4.48) and \mfr{} (2.91), indicating severe overfitting to X-ray data and poor generalization to other modalities.

\begin{revblock}
For \texttt{Satellite}, \texttt{RSICD-CLIP} improves clean \acc{} (0.91) and shows an extreme \rce{} of 22.15.
This value should not be read as a 22-fold loss of robustness: in absolute terms its corruption error is 0.36 against the baseline's 0.33, and its \mce{} is 1.11.
The discrepancy arises because the \clip{} baseline degrades only marginally under the \texttt{Satellite} corruption set, so the denominator of \rce{} is close to zero.
This is the same near-zero-denominator effect we flag for the foundation models in \autoref{sec:evalmodels}, and it is why we report CE alongside \rce{} here.
Read through CE and \mce{}, the pattern for \texttt{RSICD-CLIP} is a modest robustness cost accompanying a clear gain in clean accuracy.

\paragraph{Why specialization costs robustness}
\label{par:whyspecialization}
\linelabel{par:whyspecializationLN}
The medical models form a graded series: \texttt{BiomedCLIP} (broad biomedical data) matches the baseline's clean \acc{} (0.97) at essentially unchanged corruption cost (CE 0.30 vs.\ 0.28, \mce{} 1.03); \texttt{PubMedCLIP} (narrower) loses a little of both (0.92, CE 0.34, \mce{} 1.40); and \texttt{XrayCLIP} (single modality) collapses (0.40, CE 0.69, \mce{} 4.48).
The cost thus tracks the narrowness of the adaptation corpus.

The results point to two distinct effects.
The first is genuine robustness loss: \texttt{PubMedCLIP} and \texttt{RSICD-CLIP} retain competitive clean accuracy but show larger corruption-induced degradation, indicating increased sensitivity to perturbations.
The second is loss of \emph{coverage}: \texttt{XrayCLIP} already performs poorly on clean inputs from the seven non-radiographic modalities, so its high \mce{} largely reflects poor clean generalization rather than corruption sensitivity alone.
Its low \rce{} of 0.51 is consistent with the model already operating near its clean-performance floor, where \rce{} becomes less informative.
A large \mce{} for a specialized model should therefore be interpreted together with its clean performance and viewed as evidence of fragility only when the model adequately covers the target data before corruption.
\end{revblock}
\begin{revblock}
\subsection{How do adaptation and compressed model variants affect robustness?}
\label{sec:evaladaptcompress}
\linelabel{sec:evaladaptcompressLN}

\paragraph{Answer}
Training-free few-shot adaptation improves both clean accuracy and robustness across the evaluated domains, whereas efficient distilled models show strongly domain-dependent robustness.

\paragraph{Experimental Setup}
Alongside the full-size backbones, we evaluate two further families of modified \clip{} models under the same protocol, covering adaptation and efficient-model regimes.
For the latter, we evaluate the \texttt{B} and \texttt{S2} variants of \texttt{MobileCLIP}~\citep{vasu2024mobileclip}, which combine compact architectures with multi-modal reinforced training based on knowledge transfer from larger vision-language models.
For \emph{adaptation}, we apply the training-free \emph{Tip-Adapter}~\citep{zhang2022tip} to the frozen \clip{} \texttt{ViT-L/14}: sixteen labelled images per class, held out from the test set, are cached and blended into the zero-shot logits, with no gradient training and using the hyper-parameters recommended by the authors.
\rev{This makes Tip-Adapter the only model in this comparison that has seen any labelled data from the target domain: no weights are updated, but its cache is built from real, in-domain examples, unlike the CLIP baseline and both MobileCLIP variants, which remain fully zero-shot.}
Both are compared against the \clip{} baseline on the six domains of \autoref{sec:evalmodels} in \autoref{tab:adapt_compress}.

\linelabel{tab:adapt_compressLN}
\begin{table}[tb]
\centering
\ifhighlight\color{red}\fi
\scriptsize
\caption[Robustness of adapted and compressed \clip{} variants]{\ifhighlight\color{red}\fi Clean balanced accuracy and mean corruption error, relative to the \clip{} \texttt{ViT-L/14} baseline, for a training-free adapter and efficient \texttt{MobileCLIP} variants.}
\label{tab:adapt_compress}
\begin{tabular}{p{0.2\textwidth}|>{\centering\arraybackslash}p{0.06\textwidth}>{\centering\arraybackslash}p{0.06\textwidth}|>{\centering\arraybackslash}p{0.06\textwidth}>{\centering\arraybackslash}p{0.06\textwidth}|>{\centering\arraybackslash}p{0.06\textwidth}>{\centering\arraybackslash}p{0.06\textwidth}}
\toprule
 & \multicolumn{2}{c}{\texttt{Driving}} & \multicolumn{2}{|c}{\texttt{Handheld}} & \multicolumn{2}{|c}{\texttt{Manufact.}} \\
Model & Acc\,$\uparrow$ & mCE\,$\downarrow$ & Acc\,$\uparrow$ & mCE\,$\downarrow$ & Acc\,$\uparrow$ & mCE\,$\downarrow$ \\
\midrule
CLIP (ViT-L/14) & 0.74 & 1.00 & 0.85 & 1.00 & 0.80 & 1.00 \\
Tip-Adapter & 0.79 & 0.85 & 0.88 & 0.91 & \textbf{1.00} & \textbf{0.55} \\
MobileCLIP-B & 0.78 & 0.93 & \textbf{0.91} & \textbf{0.82} & 0.91 & 0.60 \\
MobileCLIP-S2 & \textbf{0.88} & \textbf{0.69} & 0.88 & 0.95 & 0.88 & 0.65 \\
\midrule
 & \multicolumn{2}{c}{\texttt{Medical}} & \multicolumn{2}{|c}{\texttt{People}} & \multicolumn{2}{|c}{\texttt{Satellite}} \\
Model & Acc\,$\uparrow$ & mCE\,$\downarrow$ & Acc\,$\uparrow$ & mCE\,$\downarrow$ & Acc\,$\uparrow$ & mCE\,$\downarrow$ \\
\midrule
CLIP (ViT-L/14) & 0.97 & 1.00 & 0.60 & 1.00 & 0.85 & 1.00 \\
Tip-Adapter & \textbf{0.98} & \textbf{0.81} & 0.65 & 0.92 & \textbf{0.93} & \textbf{0.79} \\
MobileCLIP-B & 0.75 & 2.12 & \textbf{0.71} & \textbf{0.85} & 0.86 & 0.94 \\
MobileCLIP-S2 & 0.78 & 2.07 & 0.61 & 1.03 & 0.84 & 1.20 \\
\bottomrule
\end{tabular}

\end{table}

\paragraph{Results}
The Tip-Adapter improves clean \acc{} over the baseline in every domain, most strongly on \texttt{Manufacturing} ($0.80 \rightarrow 1.00$), while also yielding lower corruption error throughout ($\mce{} \le 0.92$).
\rev{Part of this clean-accuracy gain is attributable to the sixteen in-domain images per class in its cache: Tip-Adapter is the only model evaluated here with any exposure, gradient-free or not, to labelled examples from the target domain.}
This differs from the specialized models in \autoref{sec:evalfinetune}, for which domain adaptation provided no consistent robustness benefit.

However, the Tip-Adapter is not uniformly the most robust method:
\texttt{MobileCLIP-S2} attains both higher clean \acc{} and lower \mce{} than Tip-Adapter on \texttt{Driving}, and \texttt{MobileCLIP-B} does the same on \texttt{People}.
More generally, \texttt{MobileCLIP} exhibits strongly domain-dependent robustness, with substantially higher corruption error on \texttt{Medical} ($\mce{} \approx 2.1$) but lower corruption error on \texttt{Manufacturing} ($\mce{} \approx 0.6$).
Thus, compact distilled models do not exhibit a uniform robustness penalty across domains.
For both families, the label-free consistency metric remains an accurate proxy for accuracy, as quantified across all model families in \autoref{sec:evalcorrelation}.
\end{revblock}
\subsection{How Does Model Architecture Affect Robustness?}
\label{sec:evalarchitecture}
\paragraph{Answer}
Transformer-based models with higher capacity\rev{, and in particular higher input resolution,} tend to exhibit superior resilience to corruptions.
Finer spatial granularity via smaller patch sizes has mixed effects.
\\

\paragraph{Experimental Setup}
We compare a series of \clip{} model variants differing in architecture (ResNet vs. Vision Transformer), patch size, and input resolution.
All models were trained on the same dataset by \texttt{OpenAI} to ensure consistent pretraining conditions.
Each model is evaluated across the six real-world application domains introduced in \autoref{par:applications}, using the corresponding domain-specific corruption sets described in \autoref{sec:evalspec}.
For each corruption, we compute \acc{} as the primary performance metric.
Additionally, we report \mce{}, \rce{}, and \mfr{} relative to a \clip{} \texttt{ViT-L/14} baseline, following the definitions from \autoref{par:metrics}.
\linelabel{sec:evalarchitectureLN}\rev{These variants are evaluated through the \texttt{open\_clip} implementation; its \texttt{ViT-L/14} baseline reproduces the \texttt{transformers} \clip{} of \autoref{sec:evalmodels} to within $0.02$ clean accuracy across domains, so the anchor is consistent with the main comparison.}
A full comparison of results is provided in \ref{app:architecture_models_metrics}, with selected results shown in \autoref{tab:architecture_summary}.

\paragraph{Results}
The results from \autoref{tab:architecture_summary} indicate several consistent trends:

\begin{itemize}
    \item \textbf{Transformer vs. ResNet:} Vision Transformer (ViT) models \rev{generally} outperform ResNet-based architectures in both clean \acc{} and robustness. \rev{\texttt{ResNet-50} and \texttt{ResNet-101} show the lowest \acc{} and the highest \mce{} in most domains.}

    \item \textbf{Patch size:} \texttt{ViT-B/16} does not consistently outperform \texttt{ViT-B/32}.
    In both clean \acc{} and \mce{}, there is no clear advantage for one of the two architectures.

    \item \textbf{Resolution:} \texttt{ViT-L/14@336} achieves lower \mce{} than the \texttt{ViT-L/14} baseline in all six domains, indicating improved robustness with higher input resolution.
    Gains in clean \acc{} are observed in five of the six application scenarios.

    \item \rev{\textbf{Best overall model:} \texttt{ViT-L/14@336} emerges as the most robust architecture in our comparison, achieving the lowest \mce{} in five of the six domains and the highest clean \acc{} in four.}
\end{itemize}

\linelabel{tab:architecture_summaryLN}
\begin{table}[tb]
\centering
\scriptsize
\caption[Robustness metrics for architectural variants of \clip{}]{Per-domain clean balanced accuracy and mean corruption error relative to \texttt{CLIP (ViT-L/14)} for six \clip{} architectural variants.}
\label{tab:architecture_summary}
\begin{tabular}{p{0.23\textwidth}|>{\centering\arraybackslash}p{0.09\textwidth}>{\centering\arraybackslash}p{0.09\textwidth}|>{\centering\arraybackslash}p{0.09\textwidth}>{\centering\arraybackslash}p{0.09\textwidth}|>{\centering\arraybackslash}p{0.09\textwidth}>{\centering\arraybackslash}p{0.09\textwidth}}
\toprule
 & \multicolumn{2}{c}{\texttt{Driving}} & \multicolumn{2}{|c}{\texttt{Handheld}} & \multicolumn{2}{|c}{\texttt{Manufacturing}} \\
Model & Acc\,$\uparrow$ & mCE\,$\downarrow$ & Acc\,$\uparrow$ & mCE\,$\downarrow$ & Acc\,$\uparrow$ & mCE\,$\downarrow$ \\
\midrule
ResNet-101 & 0.64 & 1.51 & 0.77 & 1.58 & 0.76 & 1.20 \\
ResNet-50 & 0.71 & 1.33 & 0.73 & 1.71 & 0.66 & 1.40 \\
ViT-B/16 & 0.76 & 0.99 & 0.82 & 1.25 & 0.63 & 1.34 \\
ViT-B/32 & \textbf{0.83} & 0.99 & 0.75 & 1.56 & 0.70 & 1.31 \\
ViT-L/14 (baseline) & 0.74 & 1.00 & 0.86 & 1.00 & 0.78 & 1.00 \\
ViT-L/14-336 & 0.78 & \textbf{0.85} & \textbf{0.87} & \textbf{0.92} & \textbf{0.81} & \textbf{0.91} \\
\midrule
 & \multicolumn{2}{c}{\texttt{Medical}} & \multicolumn{2}{|c}{\texttt{People}} & \multicolumn{2}{|c}{\texttt{Satellite}} \\
Model & Acc\,$\uparrow$ & mCE\,$\downarrow$ & Acc\,$\uparrow$ & mCE\,$\downarrow$ & Acc\,$\uparrow$ & mCE\,$\downarrow$ \\
\midrule
ResNet-101 & 0.75 & 2.35 & 0.61 & 1.15 & 0.74 & 1.87 \\
ResNet-50 & 0.75 & 2.51 & 0.64 & 1.08 & 0.73 & 1.94 \\
ViT-B/16 & 0.79 & 2.25 & 0.60 & 1.09 & 0.80 & 1.40 \\
ViT-B/32 & 0.86 & 1.97 & \textbf{0.74} & \textbf{0.89} & 0.76 & 1.60 \\
ViT-L/14 (baseline) & \textbf{0.97} & 1.00 & 0.60 & 1.00 & 0.85 & 1.00 \\
ViT-L/14-336 & \textbf{0.97} & \textbf{0.89} & 0.61 & 0.96 & \textbf{0.86} & \textbf{0.96} \\
\bottomrule
\end{tabular}

\end{table}

\subsection{How Does Pretraining Data Influence Robustness?}
\label{sec:evaltrainingdata}
\linelabel{sec:evaltrainingdataLN}

\paragraph{Answer}
\rev{Pretraining data strongly affect robustness, but their impact is domain-dependent.}
\\

\paragraph{Experimental Setup}
\rev{To study the influence of pretraining data, we evaluate \clip{} \texttt{ViT-L/14} models pretrained on five distinct datasets.
These datasets span different scales and data collection strategies, ranging from large-scale web corpora such as \texttt{LAION-400M}~\citep{schuhmann2021laion} and \texttt{MetaCLIP FullCC}~\citep{xu2024demystifying}, to corpora employing stronger filtering and image-text alignment criteria, including \texttt{CommonPool} and \texttt{DataComp XL}~\citep{gadre2023datacomp}, and \texttt{DFN2B}~\citep{fang2023data}.
This selection allows us to examine how dataset scale and curation strategy relate to downstream accuracy and robustness.
We also include the proprietary \texttt{OpenAI}~\citep{radford2021learning} model as a reference baseline.}

All models are evaluated under the domain-specific corruption sets from \autoref{sec:evalspec} across six application domains.
We report \acc{} on clean inputs and \mce{} in \autoref{tab:trainingdata_summary}.
Full per-domain results with \rce{} and \mfr{} are provided in \autoref{tab:trainingdata_models_metrics} of \ref{app:trainingdata_models_metrics}.

\linelabel{tab:trainingdata_summaryLN}
\begin{table}[tb]
\centering
\scriptsize
\caption[Robustness metrics for \clip{} pretraining datasets]{Per-domain clean balanced accuracy and mean corruption error for \texttt{CLIP ViT\--L/14} variants pretrained on different datasets.}
\label{tab:trainingdata_summary}
\begin{tabular}{p{0.23\textwidth}|>{\centering\arraybackslash}p{0.09\textwidth}>{\centering\arraybackslash}p{0.09\textwidth}|>{\centering\arraybackslash}p{0.09\textwidth}>{\centering\arraybackslash}p{0.09\textwidth}|>{\centering\arraybackslash}p{0.09\textwidth}>{\centering\arraybackslash}p{0.09\textwidth}}
\toprule
 & \multicolumn{2}{c}{\texttt{Driving}} & \multicolumn{2}{|c}{\texttt{Handheld}} & \multicolumn{2}{|c}{\texttt{Manufacturing}} \\
Dataset & Acc\,$\uparrow$ & mCE\,$\downarrow$ & Acc\,$\uparrow$ & mCE\,$\downarrow$ & Acc\,$\uparrow$ & mCE\,$\downarrow$ \\
\midrule
CommonPool & \textbf{0.93} & \textbf{0.60} & 0.92 & 0.82 & 0.91 & 0.64 \\
DFN2B & 0.85 & 0.76 & \textbf{0.93} & 0.75 & \textbf{0.95} & \textbf{0.50} \\
DataComp XL & 0.89 & 0.72 & \textbf{0.93} & \textbf{0.73} & 0.90 & 0.66 \\
LAION400M & 0.89 & 0.75 & 0.89 & 1.05 & 0.88 & 0.69 \\
MetaCLIP FullCC & 0.63 & 1.56 & 0.91 & 0.80 & 0.87 & 0.67 \\
OpenAI (baseline) & 0.74 & 1.00 & 0.86 & 1.00 & 0.78 & 1.00 \\
\midrule
 & \multicolumn{2}{c}{\texttt{Medical}} & \multicolumn{2}{|c}{\texttt{People}} & \multicolumn{2}{|c}{\texttt{Satellite}} \\
Dataset & Acc\,$\uparrow$ & mCE\,$\downarrow$ & Acc\,$\uparrow$ & mCE\,$\downarrow$ & Acc\,$\uparrow$ & mCE\,$\downarrow$ \\
\midrule
CommonPool & 0.91 & 1.28 & 0.50 & 1.29 & \textbf{0.91} & 0.91 \\
DFN2B & 0.86 & 1.68 & 0.66 & 0.97 & 0.89 & 1.04 \\
DataComp XL & 0.74 & 2.26 & 0.48 & 1.39 & 0.88 & 0.94 \\
LAION400M & 0.69 & 2.70 & \textbf{0.67} & \textbf{0.95} & 0.85 & 1.19 \\
MetaCLIP FullCC & 0.87 & 1.42 & 0.62 & 1.10 & 0.89 & \textbf{0.86} \\
OpenAI (baseline) & \textbf{0.97} & \textbf{1.00} & 0.60 & 1.00 & 0.85 & 1.00 \\
\bottomrule
\end{tabular}

\end{table}

\paragraph{Results}
\rev{The results in \autoref{tab:trainingdata_summary} show that pretraining data have a substantial but domain-dependent effect on both clean \acc{} and robustness.
Curated datasets are frequently among the strongest models.
For instance, \texttt{CommonPool} achieves top-tier performance in \texttt{Driving} (0.93 \acc{}, 0.60 \mce{}) and \texttt{DFN2B} leads in \texttt{Manufacturing} (0.95 \acc{}, 0.50 \mce{}), while \texttt{LAION400M} shows a notable robustness deficit in \texttt{Medical} (2.70 \mce{}).}

\rev{However, this pattern is not universal.
In \texttt{Medical}, the \texttt{OpenAI} baseline attains both the highest clean \acc{} (0.97) and the lowest \mce{}, whereas several of the more strongly curated models degrade substantially.
\texttt{People} provides another counterexample: \texttt{LAION400M} is both the most accurate and robust, while \texttt{CommonPool} and \texttt{DataComp XL} perform worse.
Together, these results suggest that neither dataset scale nor curation alone determines robustness; the effectiveness of a pretraining corpus depends strongly on the downstream domain.}

\subsection{\rev{Can robustness be evaluated without labeled data?}}
\label{sec:evalcorrelation}
\linelabel{sec:evalcorrelationLN}
\paragraph{Answer}
\begin{revblock}
Largely yes.
\lfp{} tracks supervised robustness across models and domains, but is less reliable for near-ties and consistently wrong predictors.
\end{revblock}
\\

\begin{figure}[tb]
    \centering
    \includegraphics[width=0.95\textwidth]{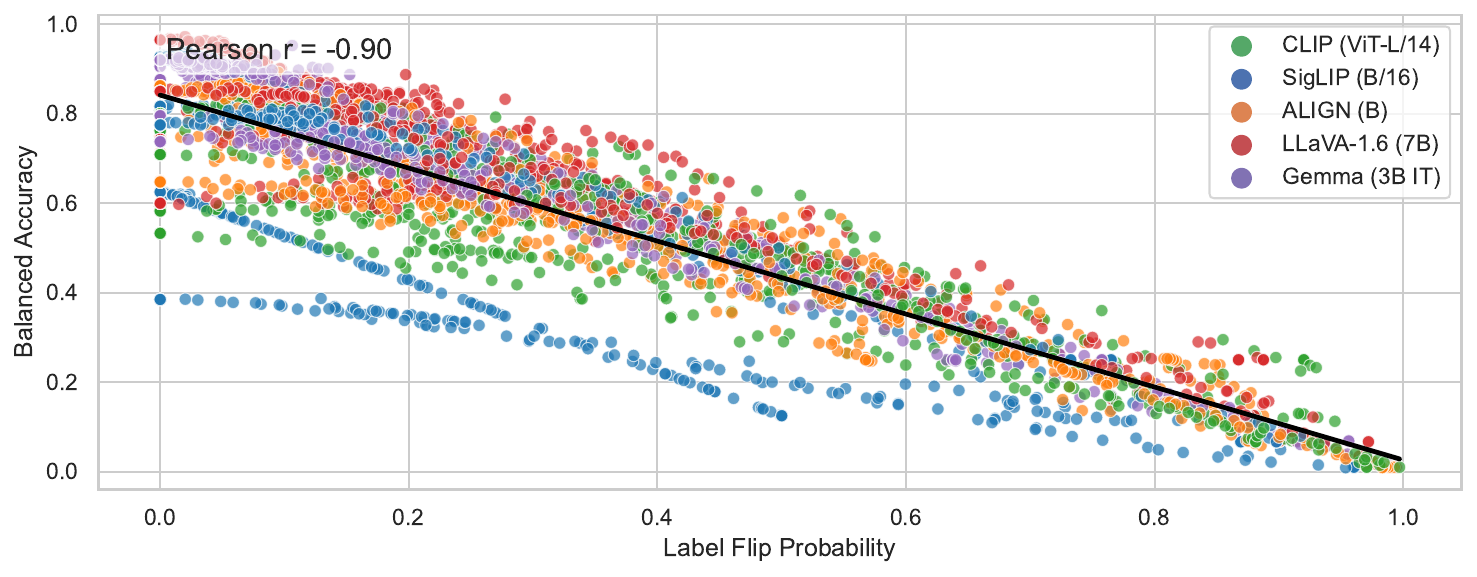}
    \caption[Correlation between \lfp{} and \acc{}]{\ifhighlight\color{red}\fi Correlation between \lfp{} and \acc{} across all domains, models, and corruption types. Each point represents a specific model-domain-corruption-intensity combination.
    The pooled Pearson correlation is \( r = -0.90 \).}
    \label{fig:correlation_all}
\end{figure}

\paragraph{Experimental Setup}
We reuse the six-domain robustness experiment of \autoref{sec:evalmodels} and ask whether \lfp{}, which needs no labels, can substitute for the supervised \acc{} (both defined in \autoref{par:metrics}).
For every model, domain, corruption type and severity we correlate the two.
\rev{Because a single pooled coefficient conflates several sources of variation, we additionally decompose it and report model-level rank agreement.}

\paragraph{Results}
\linelabel{fig:correlation_allLN}\rev{\autoref{fig:correlation_all} plots \acc{} against \lfp{} over all model-domain-corruption-severity cells, with a pooled Pearson correlation of $r = -0.90$: flip-prone inputs are the ones models misclassify.}

\begin{revblock}
This pooled value mixes two effects.
Within a fixed model and domain, higher severity lowers \acc{} and raises \lfp{} (median $r = -0.99$), but this only restates that corruption hurts.
The question relevant for label-free \emph{model selection} is between models: ranked by their per-domain means, a lower flip rate identifies the more accurate model (median $r = -0.96$).
Rank agreement is weaker.
\autoref{tab:rank_agreement} reports the per-domain Spearman $\rho$ for all three comparisons: the correct sign holds in every one of the 18 domain--comparison cells (median $\rho = -0.65$ against \acc{}, $+0.60$ against \mce{}, $+0.70$ against \mfr{}), but with five models per domain no $p$ falls below $0.017$.
\lfp{} thus reliably separates clearly robust from clearly non-robust models and resolves near-ties less well; \texttt{Medical} is the weakest domain in all three comparisons (between-model $r = -0.36$, $\rho = -0.30$ for \acc{} vs.\ \lfp{}), consistent with it being the domain where the five models are most tightly clustered.

\linelabel{tab:rank_agreementLN}
\begin{table}[tb]
\centering
\scriptsize
\caption[Per-domain rank agreement between LFP and supervised metrics]{Per-domain Spearman rank correlation between the label-free \lfp{}-based model ranking and the supervised \acc{}-, \mce{}- and \mfr{}-based rankings ($n=5$ models per domain).}
\label{tab:rank_agreement}
\begin{tabular}{lccc}
\toprule
Domain & Acc vs.\ \lfp{} & mCE vs.\ \lfp{} & mCE vs.\ mFR \\
\midrule
Driving       & $-0.90$ & $+0.60$ & $+0.60$ \\
Handheld      & $-0.60$ & $+0.60$ & $+0.60$ \\
Manufacturing & $-0.90$ & $+0.50$ & $+0.80$ \\
Medical       & $-0.30$ & $+0.30$ & $+0.40$ \\
People        & $-0.70$ & $+1.00$ & $+0.90$ \\
Satellite     & $-0.60$ & $+0.90$ & $+0.90$ \\
\midrule
Median        & $-0.65$ & $+0.60$ & $+0.70$ \\
\bottomrule
\end{tabular}

\end{table}
\end{revblock}

\begin{revblock}
\paragraph{When \lfp{} fails}
\label{par:lfpfailure}
\linelabel{par:lfpfailureLN}
\lfp{} measures prediction \emph{consistency}, not correctness, so a consistently wrong model is indistinguishable from a consistently right one; we flag an image as \emph{consistently wrong} when it is misclassified on the clean input and its mean flip rate stays below $0.1$.
In aggregate this is minor: across the 30 model-domain cells misclassified inputs flip far more than correct ones (median gap $+0.18$, inverted in only 2 cells), and a median of $2.3\%$ of low-flip images are in fact wrong.
It becomes severe in exactly one case, \llava{} on \texttt{Medical}, where $37\%$ of images are consistently wrong at flip rate $0.00$: the model emits a single class (\texttt{Breast Mammography Image}) under every corruption, so \lfp{} reports maximal stability for a degenerate predictor.

Both such cases can be diagnosed without labels.
The consistently-wrong predictions collapse to few distinct classes, $1.1$ of eight on the \texttt{Medical} failure against $1.9$ when correct, whereas on \texttt{Manufacturing}, where \lfp{} still separates the wrong inputs (flip $0.42$), no collapse occurs; the distinct-prediction count is thus a cheap, label-free flag.
For the contrastive variants, confidence explains what \lfp{} misses: the overlooked errors carry mean top-1 confidence $0.78$, as high as correct predictions ($0.76$) and far above the errors \lfp{} catches ($0.51$).
\lfp{} therefore misses precisely the \emph{over-confident} errors and is least reliable when a model is poorly calibrated (the consistently-wrong share does not track expected calibration error, Spearman $\rho = -0.04$, $n = 7$).
Confidence is undefined for the autoregressive models, whose outputs carry no score.
\end{revblock}

\begin{revblock}
\paragraph{Generality across model families}
\label{par:lfpcompression}
\linelabel{par:lfpcompressionLN}
The validation above pools the five foundation VLMs, but the within-model relationship holds for every family in the paper.
Computed per model and domain, the \acc{}--\lfp{} correlation is negative for all $120$ model-domain combinations, spanning the foundation VLMs, the architectural and pretraining variants (\autoref{sec:evalarchitecture}, \autoref{sec:evaltrainingdata}), and the adapter and compressed models of \autoref{sec:evaladaptcompress}: median $r = -0.99$, mean $-0.95$, weakest $-0.71$ (\autoref{tab:lfp_family}).
Neither task-aware adaptation nor feature-space compression weakens it, so the only way \lfp{} misleads is the consistently-wrong predictor above.
\end{revblock}

\begin{table}[tb]
\centering
\ifhighlight\color{red}\fi
\scriptsize
\caption[Within-model \lfp{}--\acc{} correlation by model family]{\ifhighlight\color{red}\fi Within-model correlation between \acc{} and \lfp{}, computed per model and domain, summarized over each model family. ``Weakest'' is the least negative coefficient among the $n$ model--domain combinations in the family.}
\label{tab:lfp_family}
\begin{tabular}{lcccc}
\toprule
Model family & $n$ & Mean $r$ & Median $r$ & Weakest $r$ \\
\midrule
Foundation VLMs (\autoref{sec:evalmodels}) & $30$ & $-0.96$ & $-0.98$ & $-0.79$ \\
Architecture variants (\autoref{sec:evalarchitecture}) & $36$ & $-0.95$ & $-0.98$ & $-0.77$ \\
Pretraining variants (\autoref{sec:evaltrainingdata}) & $36$ & $-0.95$ & $-0.99$ & $-0.71$ \\
Training-free adapter (\autoref{sec:evaladaptcompress}) & $6$ & $-0.95$ & $-1.00$ & $-0.85$ \\
Compressed \texttt{MobileCLIP} (\autoref{sec:evaladaptcompress}) & $12$ & $-0.96$ & $-0.99$ & $-0.83$ \\
\midrule
\textbf{All families} & $\mathbf{120}$ & $\mathbf{-0.95}$ & $\mathbf{-0.99}$ & $\mathbf{-0.71}$ \\
\bottomrule
\end{tabular}

\end{table}
\subsection{\rev{Are the Selected Corruptions Predictive of a Real Domain Shift?}}
\label{sec:evalrealshift}
\linelabel{sec:evalrealshiftLN}

\paragraph{\rev{Answer}}
\begin{revblock}
Yes.
Synthetic corruption robustness predicts the model ranking under a real day-to-night shift ($\rho = 0.90$), with the label-free \lfp{} ranking showing the same agreement.
\end{revblock}
\\

\paragraph{\rev{Experimental Setup}}
\begin{revblock}
All experiments so far measure robustness by applying \emph{synthetic} corruptions to a clean reference set.
Here we test whether that synthetic robustness is predictive of degradation under a real, non-synthetic shift, using CODaN~\citep{lengyel2021zeroshot}, a ten-class object-recognition dataset with a day split and a night split (2500 images each, 250 per class) that share the same label space and object categories but were photographed under genuinely different acquisition conditions.

We treat the \emph{day} split as the clean reference set: this is where we apply the LLM-selected corruption set and compute the usual synthetic robustness metrics, \mce{} (supervised) and \lfp{} (label-free).
The corruption set is generated using the same reference LLM (\texttt{GPT-4o}), which combines generic photometric and geometric corruptions used across domains (\texttt{Brightness}, \texttt{Contrast}, \texttt{GaussianNoise}, \texttt{MotionBlur}) with corruptions specific to an outdoor day/night setting (\texttt{Shadow}, \texttt{CloudGenerator}, \texttt{Rain}).
The \emph{night} split serves as a real, non-synthetic corruption: instead of a synthetically perturbed day image, it consists of independently photographed night-time images of the same classes.
The real degradation a model suffers is therefore the drop in clean accuracy from the day split to the night split.

Because \lfp{} requires comparing a model's prediction on an image against its prediction on a corrupted version of that same image, it cannot be computed across the day/night shift: a night image is not a corrupted version of any specific day image.
\lfp{} is therefore only available on the synthetic side, computed on the day split.

The five VLMs from \autoref{par:models} are evaluated on both splits.
We then test whether ranking the models by their \emph{synthetic} robustness on the day split, using \mce{} (supervised) and separately using \lfp{} (label-free), predicts their ranking by \emph{real} degradation, i.e.\ the measured day-to-night accuracy drop, using Spearman and Kendall rank correlation.
We further test whether the \lfp{}--\acc{} relationship established in \autoref{sec:evalcorrelation} persists within the (real) night split.
\end{revblock}

\paragraph{\rev{Results}}
\begin{revblock}
\autoref{tab:codan} reports, for each model, clean accuracy on the day and night splits, the real day-to-night accuracy drop, the synthetic \mce{} measured on day images, and the day \lfp{}.
The real shift is modest, with accuracy changes spanning only $-0.03$ to $+0.03$.
What varies systematically is the \emph{ordering}: the model most robust to the synthetic set (\llava, \mce{} $0.71$) is essentially unaffected by the real shift, whereas the least robust (\alignmodel, \mce{} $1.69$) degrades the most.

\begin{table}[tb]
\centering
\ifhighlight\color{red}\fi
\scriptsize
\caption[CODaN day/night results]{\ifhighlight\color{red}\fi Real day-to-night shift on CODaN. Synthetic \mce{} and \lfp{} are measured on the day split; the real drop is the day-to-night change in clean accuracy. Rows are ranked by synthetic \mce{} (best to worst); the bracketed number after each value is that model's rank \emph{on that column alone} (1 = best), so a value's rank need not match its row position outside the \mce{} column itself.}
\label{tab:codan}
\begin{tabular}{lccccc}
\toprule
Model & Day Acc & Night Acc & Real drop & Synth.\,mCE & LFP \\
\midrule
LLAVA-1.6 7B & 0.970 {\scriptsize(1)} & 0.961 {\scriptsize(1)} & +0.009 {\scriptsize(2)} & 0.710 {\scriptsize(1)} & 0.017 {\scriptsize(1)} \\
CLIP (ViT-L/14) & 0.924 {\scriptsize(5)} & 0.950 {\scriptsize(2)} & -0.026 {\scriptsize(1)} & 1.000 {\scriptsize(2)} & 0.034 {\scriptsize(2)} \\
GEMMA 3-4B & 0.946 {\scriptsize(3)} & 0.928 {\scriptsize(3)} & +0.018 {\scriptsize(3)} & 1.082 {\scriptsize(3)} & 0.037 {\scriptsize(3)} \\
SigLip (B/16) & 0.953 {\scriptsize(2)} & 0.926 {\scriptsize(4)} & +0.027 {\scriptsize(4)} & 1.220 {\scriptsize(4)} & 0.043 {\scriptsize(4)} \\
ALIGN (B) & 0.931 {\scriptsize(4)} & 0.903 {\scriptsize(5)} & +0.028 {\scriptsize(5)} & 1.692 {\scriptsize(5)} & 0.053 {\scriptsize(5)} \\
\bottomrule
\end{tabular}

\end{table}

Two findings follow.
First, ranking the models by their \emph{synthetic} robustness on the day split agrees with ranking them by the \emph{real} day-to-night accuracy drop: at $\rho = 0.90$ (Kendall $\tau = 0.80$) for the supervised \mce{} ranking, and equally well ($\rho = 0.90$) for the label-free \lfp{} ranking.
With only five models this is a low-power test, but the effect is consistent and in the predicted direction for both the supervised and the label-free metric.
Second, the \lfp{}--\acc{} relationship from \autoref{sec:evalcorrelation} persists \emph{within} the real night split (between-model Pearson $r = -1.0$), indicating that the label-free metric remains informative under a genuine distribution shift, even though it cannot be computed across the shift itself.
\end{revblock}

\paragraph{\rev{Limitation}}
\begin{revblock}
CODaN's day and night images are different photographs and not paired captures of the same scene.
\lfp{} is therefore computed \emph{within} each split, never across the shift, since a label flip is only defined for a corrupted version of a specific image.
This experiment consequently validates whether synthetic robustness is predictive of real degradation at the level of model \emph{ranking}; it does not claim that a specific corruption at a specific severity is a substitute for the real shift.
\end{revblock}
\section{Conclusion and Future Work}
\label{sec:conclusion}
\linelabel{sec:conclusionLN}

In this work, we introduced \deepbench, a modular and label-free evaluation framework for assessing the domain-specific robustness of VLMs.
Unlike standard robustness benchmarks that focus on synthetic or generalized corruptions, \deepbench{} enables tailored evaluation by leveraging LLMs to generate corruption strategies grounded in real-world deployment scenarios.
This approach provides a scalable, zero-shot robustness benchmarking pipeline that accommodates the growing diversity of VLM use cases—without relying on expensive labeled datasets.

Through extensive experiments across six real-world application domains and five state-of-the-art VLMs, we uncover key insights into what makes models robust: 
architectural choices such as larger backbones and higher-resolution inputs improve resilience; 
pretraining on semantically curated data\-sets yields more stable performance than relying on noisy web-scale data; 
and contrary to common practice, domain-specific fine-tuning does not universally enhance robustness.
\rev{We further show that robustness measured under the synthetic corruptions is predictive of the degradation the models suffer under a real day-to-night shift.}
Finally, we demonstrate that prediction consistency, quantified via LFP, is a \rev{useful} unsupervised signal of robustness, correlating with supervised accuracy across corruption types and intensities\rev{, while noting that its agreement with accuracy-based model rankings is weakest in domains where the candidate models perform similarly}.

\paragraph{Limitations}
While \deepbench{} aims to make robustness evaluation more accessible and domain-aware, it still relies on manually defined corruption primitives and the expressive power of LLMs for context translation.
The set of corruptions considered in this work is not exhaustive and represents only one practical instantiation of the framework. While sufficient to demonstrate the core methodology, a broader and more diverse corruption space may be required to fully capture the nuances of certain deployment environments. 
\rev{Our robustness metrics are computed mainly under synthetic, LLM-selected corruptions. We validate these against a genuine day-to-night shift (\autoref{sec:evalrealshift}), where the synthetic and real model rankings agree, but this is a single real shift, and a broader range of real-world conditions would give a more complete picture.}
\deepbench{} is designed to support such extensions, and expanding the corruption set is a natural direction for future work.

Although the framework is general and only requires a model, dataset, and evaluation metric to assess robustness under arbitrary perturbations, our experiments focus on image classification to provide a grounded and controlled evaluation.
Additionally, LFP, while effective as a proxy for robustness, may be sensitive to thresholding and sampling strategies, which warrants further investigation.
\rev{Because \lfp{} compares each image's prediction against its own clean prediction, it is defined only within a distribution and cannot be computed across an unpaired real shift such as day versus night;
and because it measures consistency rather than correctness, it can be misled by a confidently and consistently wrong model, a failure mode we characterise and tie to calibration in \autoref{par:lfpfailure}. Finally, \rce{} is ill-conditioned when the baseline barely degrades, so we report it together with the absolute corruption error.}

\paragraph{Future Work}
While \deepbench{} is designed to support arbitrary corruption types and broader task settings beyond classification, in this work we focused on image classification to provide a controlled and comparable evaluation across models and domains. Future experiments will extend our evaluation to additional tasks and incorporate a wider range of corruption categories (not only synthetic).

\section*{Acknowledgements}

\begin{revblock}
We thank the Action Editor and the anonymous reviewers, whose careful and constructive feedback led to several improvements to this article.
\end{revblock}

This research was funded by the \textit{Deutsche Forschungsgemeinschaft (DFG, German Research Foundation)} via the Project ApplFM (\texttt{528483508}) and the \textit{Institut für angewandte Forschung Berlin (IFAF, Berlin Institute for Applied Research)} via Project TrustAdHocAI (TAHAI).

 \section*{Declaration of interests}
The authors declare no competing financial or non-financial interests related to this work.
This research was conducted independently and is not affiliated with or endorsed by any of the organizations that developed the evaluated models or datasets.

\section*{Author Contributions}

\begin{itemize}
  \item \textbf{MK:} Conceptualization; Data curation; Formal analysis; Investigation; Methodology; Resources; Software; Validation; Visualization; Writing - original draft.
  
  \item \textbf{RH:} Data curation; Resources; Software; Visualization.
  
  \item \textbf{DB:} Project administration; Resources; Software.
  
  \item \textbf{ER:} Conceptualization; Funding acquisition; Methodology; Project administration; Supervision; Validation; Writing - review \& editing;
  
\end{itemize}

\clearpage

\appendix

\section{Prompts}
\label{app:prompts}

This appendix presents the prompt templates used to generate both the domain-specific augmentation strategies and the classification outputs for autoregressive VLMs.
The prompts are carefully designed to elicit structured, relevant, and interpretable responses from LLMs, ensuring consistent output across different tasks and domains.

\subsection{Prompting for Domain-Specific Corruption Selection}



To guide the LLM in selecting appropriate image corruptions for a given application domain, we use a structured text prompt that includes a brief role assignment (e.g., “You are an expert in data augmentation for deep learning”), a description of the domain (including image source and task context), a list of available augmentation operations with brief descriptions, and explicit instructions on the expected output format. An example prompt for the medical imaging domain is shown in \autoref{lst:prompting_example}.

\begin{lstlisting}[basicstyle=\ttfamily\tiny, caption={Prompting template for domain-specific corruption selection}, label={lst:prompting_example}]
[User] 
You are an expert in data augmentation for deep learning. 

I need augmentation recommendations for the following domain:
"The knee osteoarthritis dataset is sourced from the Osteoarthritis Initiative (OAI) and contains frontal X-ray images of knee joints, showing the bone structure and joint space, which are labeled according to the Kellgren-Lawrence (KL) grading system."

Provide a list of augmentation names with a brief explanation of why each is useful in this domain.

The following augmentations are available:
- Shadow: Adds synthetic shadows to an image to simulate lighting conditions.
- PerspectiveTransformation: Warps the image by changing its perspective, as if viewed from a different angle.
- GridDistortion: Distorts the image by applying a grid-like warping effect, bending specific areas.
- ImageFlipHorizontal: Flips the image along the vertical axis, mirroring it horizontally.
- ImageFlipVertical: Flips the image along the horizontal axis, mirroring it vertically.
- SaltPepperNoise: Adds random white and black dots to the image, mimicking noisy pixels.
- HistEqualization: Adjusts the image's contrast by redistributing its brightness levels more evenly.
- Contrast: Alters the difference between light and dark areas to make the image appear more or less vivid.
- Brightness: Changes the overall lightness or darkness of the image.
- ImageRotation: Rotates the image by a specified angle, keeping its contents intact.
- GaussianNoise: Adds random, fine-grained noise following a Gaussian distribution to simulate sensor noise.
- GridElasticDeformation: Applies a rubber-sheet-like deformation to the image, bending it smoothly.
- MotionBlur: Blurs the image to simulate movement, as if the camera or object was in motion.
- GaussianBlur: Smoothens the image by blurring it, reducing fine details or noise.
- GlobalColourShift: Adjusts the overall color balance of the image, shifting its tones globally.
- Rain: Adds synthetic raindrop effects or streaks to mimic rainy conditions.
- CloudGenerator: Overlays or generates cloud-like textures in the image, simulating an overcast sky.

Using these augmentations, provide recommendations in the following format:

Example:
1. HistEqualization: Enhancing contrast through histogram equalization is crucial for highlighting subtle differences in knee joint structures. This helps the model identify small variations indicative of arthritis progression.
2. GaussianBlur: Simulates blurring effects that may occur in real-world imaging, helping the model learn to handle reduced detail while still identifying key features.
3. ImageRotation: Slightly rotating images introduces variability to account for different imaging angles.
This improves the model's robustness to positional variations in medical scans.

Only output the list of augmentations and explanations without any additional text.
Now, generate recommendations specific to the domain provided.
\end{lstlisting}

\subsection{Prompting Zero-Shot Classification of VLMs}

For evaluating autoregressive VLMs such as LLaVA and Gemma 3, we use a prompt format designed for zero-shot image classification.
The prompt consists of a system message that defines the model's role, followed by a user message that includes an image and a list of candidate labels.
The model is instructed to respond with only the most appropriate label from the list.
An abstracted version of this prompt is shown in \autoref{lst:prompting_llava}.

\begin{lstlisting}[basicstyle=\ttfamily\tiny, caption={Prompting template for zero-shot image classification with autoregressive VLMs}, label={lst:prompting_llava}]
[User] 
system: 
You are an expert image classifier. You will be given an image and a list of possible labels. Your task is to select the most appropriate label from the given options.

user: 
[Image]

Here is an image and possible labels separated by ';': label_1; label_2; label_3. 

Select only the most appropriate label from this exact list. 
Respond with just the label name and nothing else. 
Make sure that your response is one of the labels.
\end{lstlisting}

\section{Validation of the LLM Corruption Selection}
\label{app:corruption_explanations}

\begin{table}[tbp]
\centering
\caption[Corruption selection whitelist/blacklist]{Corruptions that should always or never be selected for specific domains. This curated whitelist/blacklist reflects intuitive domain knowledge}
\label{tab:corruption_whitelist_blacklist}
{
\scriptsize
\begin{tabular}{p{0.24\textwidth}p{0.33\textwidth}p{0.33\textwidth}}
\toprule
\textbf{Corruption Type} & \textbf{Whitelist:} & \textbf{Blacklist:} \\
\midrule
\texttt{Brightness} & All domains & - \\ \midrule
\texttt{Cloud Overlay} & Satellite & Medical, Manufacturing, People \\ \midrule
\texttt{Contrast} & All domains & - \\ \midrule
\texttt{Gaussian Noise} & All domains & - \\ \midrule
\texttt{Flip (Horizontal)} & People, Satellite, Handheld &  \\  \midrule
\texttt{Flip (Vertical)} &  & Driving, People \\  \midrule
\texttt{Motion Blur} & Driving, Satellite, People & \\ \midrule
\texttt{Perspective Transform.} & Medical, People, Handheld &  \\ \midrule
\texttt{Rain} & Driving & Medical, Manufacturing \\ \midrule
\texttt{Shadow} & Driving &  \\ 
\bottomrule
\end{tabular}
}
\end{table}


To assess whether the LLMs select perturbations in a semantically meaningful way, we evaluate whether relevant corruptions are included and implausible ones are excluded.  
\autoref{fig:corruption_selection} in \autoref{sec:evalspec} shows a heatmap of the averaged selections across six domains for one representative model (\texttt{GPT-4o}).  
The behavior is consistent and interpretable: universally relevant transformations such as brightness adjustments appear across domains, whereas implausible corruptions such as rain in medical imaging or cloud overlays in manufacturing never reach the selection threshold.

Only the violated whitelist/blacklist rules appear in the main paper’s model-comparison \autoref{tab:model_violations_combined}; the full rule set is provided in \autoref{tab:corruption_whitelist_blacklist} for completeness.

The LLM not only selects plausible corruptions but also supplies a brief, contextual justification for each choice.
\autoref{tab:llm_explanations} lists illustrative excerpts from these justifications, which-on inspection by the authors-display clear domain awareness and sensible links to real-world deployment conditions.

\begin{table}[tbp]
\centering
\scriptsize
\caption[LLM explanations for corruption selection]{Example explanations provided by \texttt{GPT-4o} for selecting specific corruptions in different domains. These illustrate the contextual relevance and semantic grounding of the corruption strategies.}
\label{tab:llm_explanations}
\begin{tabular}{p{0.98\linewidth}}
\toprule
\texttt{Satellite:} \\
\textit{Adding synthetic shadows can simulate different lighting conditions that occur naturally in aerial images.
This helps the model become robust to variations in sunlight and shadow patterns, which are common in outdoor scenes.} \\
\midrule
\texttt{People:} \\
\textit{Flipping images horizontally is a simple yet effective way to increase dataset diversity.
Since facial expressions are generally symmetrical, this augmentation helps the model learn to recognize expressions regardless of the face's orientation.} \\
\midrule
\texttt{Medical:} \\
\textit{Adding salt and pepper noise can simulate pixel-level noise that may occur in digital imaging.
This helps the model learn to identify important features even in the presence of such noise, improving its robustness to image artifacts.} \\
\midrule
\texttt{Driving:} \\
\textit{Adding synthetic shadows can simulate various lighting conditions encountered in real-world driving scenarios.
This helps the model become robust to changes in illumination, which is crucial for recognizing objects under different lighting conditions.} \\
\midrule
\texttt{Handheld:} \\
\textit{Simulating motion blur helps the model learn to recognize food items even when there is slight movement during photography, such as a shaky hand or moving camera.
This improves the model's robustness to motion-related artifacts.} \\
\bottomrule
\end{tabular}
\end{table}

\section{Detailed Results for Foundation VLMs}
\label{app:foundation_vlm_metrics}
\autoref{tab:foundation_vlm_metrics} provides the full quantitative results for the robustness evaluation of five foundation VLMs (\autoref{sec:evalmodels}).
For each domain, we report the clean \acc{} and relative robustness metrics \mce{}, \rce{} and \mfr{}, all computed with respect to the baseline model \texttt{CLIP (ViT-L/14)}.

\begin{table}[tb]
\centering
\tiny
\caption[Full robustness metrics for five VLMs]{Robustness evaluation of foundation VLMs across application domains with Pearson correlation $r$ between \acc{} and \lfp{}. \mce{}, \rce{} and \mfr{} are relative to \texttt{CLIP (ViT-L/14)}.}
\label{tab:foundation_vlm_metrics}
\begin{tabular}{p{0.15\textwidth}>{\centering\arraybackslash}p{0.05\textwidth}>{\centering\arraybackslash}p{0.05\textwidth}>{\centering\arraybackslash}p{0.05\textwidth}>{\centering\arraybackslash}p{0.05\textwidth}>{\centering\arraybackslash}p{0.05\textwidth}|>{\centering\arraybackslash}p{0.05\textwidth}>{\centering\arraybackslash}p{0.05\textwidth}>{\centering\arraybackslash}p{0.05\textwidth}>{\centering\arraybackslash}p{0.05\textwidth}>{\centering\arraybackslash}p{0.05\textwidth}}
\toprule
 & \multicolumn{5}{c}{\texttt{Driving}} & \multicolumn{5}{|c}{\texttt{Handheld}} \\
Model & Acc\,$\uparrow$ & mCE\,$\downarrow$ & rCE\,$\downarrow$ & mFR\,$\downarrow$ & $r$\,$\downarrow$ & Acc\,$\uparrow$ & mCE\,$\downarrow$ & rCE\,$\downarrow$ & mFR\,$\downarrow$ & $r$\,$\downarrow$ \\
\midrule
ALIGN (B) & 0.86 & 1.05 & 10.39 & 0.91 & -0.99 & 0.65 & 1.91 & 1.91 & 2.01 & -0.98 \\
CLIP (ViT-L/14) & 0.74 & 1.00 & \textbf{1.00} & 1.00 & -0.79 & \textbf{0.85} & \textbf{1.00} & \textbf{1.00} & \textbf{1.00} & -0.99 \\
GEMMA 3-4B & 0.92 & 0.61 & 5.41 & 0.51 & -0.99 & 0.80 & 1.30 & 1.45 & 1.32 & \textbf{-1.00} \\
LLAVA-1.6 7B & \textbf{0.93} & \textbf{0.54} & 3.41 & \textbf{0.37} & \textbf{-1.00} & 0.38 & 2.51 & 1.09 & 1.52 & -0.99 \\
SigLip (B/16) & 0.80 & 1.09 & 5.94 & 0.88 & -0.96 & 0.53 & 2.17 & 1.56 & 1.83 & -0.97 \\
\midrule
 & \multicolumn{5}{c}{\texttt{Manufacturing}} & \multicolumn{5}{|c}{\texttt{Medical}} \\
Model & Acc\,$\uparrow$ & mCE\,$\downarrow$ & rCE\,$\downarrow$ & mFR\,$\downarrow$ & $r$\,$\downarrow$ & Acc\,$\uparrow$ & mCE\,$\downarrow$ & rCE\,$\downarrow$ & mFR\,$\downarrow$ & $r$\,$\downarrow$ \\
\midrule
ALIGN (B) & 0.80 & 1.16 & 1.56 & 1.09 & -0.99 & 0.71 & 2.64 & 1.03 & 1.73 & -0.95 \\
CLIP (ViT-L/14) & 0.80 & 1.00 & 1.00 & 1.00 & -0.98 & \textbf{0.97} & \textbf{1.00} & 1.00 & 1.00 & \textbf{-1.00} \\
GEMMA 3-4B & \textbf{0.91} & \textbf{0.74} & 1.30 & \textbf{0.72} & \textbf{-1.00} & 0.88 & 1.48 & \textbf{0.79} & 1.13 & -0.98 \\
LLAVA-1.6 7B & 0.81 & 1.03 & 1.45 & 0.97 & -0.99 & 0.62 & 3.19 & 0.90 & \textbf{0.62} & \textbf{-1.00} \\
SigLip (B/16) & 0.71 & 1.16 & \textbf{0.82} & 1.22 & -0.93 & 0.59 & 3.42 & 0.99 & 2.47 & -0.93 \\
\midrule
 & \multicolumn{5}{c}{\texttt{People}} & \multicolumn{5}{|c}{\texttt{Satellite}} \\
Model & Acc\,$\uparrow$ & mCE\,$\downarrow$ & rCE\,$\downarrow$ & mFR\,$\downarrow$ & $r$\,$\downarrow$ & Acc\,$\uparrow$ & mCE\,$\downarrow$ & rCE\,$\downarrow$ & mFR\,$\downarrow$ & $r$\,$\downarrow$ \\
\midrule
ALIGN (B) & 0.65 & 1.20 & 14.78 & 1.13 & -0.94 & 0.75 & 1.75 & 13.27 & 1.58 & -0.99 \\
CLIP (ViT-L/14) & 0.60 & 1.00 & \textbf{1.00} & 1.00 & -0.80 & 0.85 & \textbf{1.00} & \textbf{1.00} & \textbf{1.00} & -0.99 \\
GEMMA 3-4B & 0.74 & 0.91 & 9.35 & 0.95 & \textbf{-0.97} & \textbf{0.86} & 1.22 & 9.76 & 1.25 & -0.99 \\
LLAVA-1.6 7B & \textbf{0.78} & \textbf{0.66} & 2.40 & \textbf{0.64} & -0.96 & 0.82 & 1.36 & 7.39 & 1.12 & \textbf{-1.00} \\
SigLip (B/16) & 0.58 & 1.14 & 2.58 & 1.27 & -0.82 & 0.76 & 1.77 & 14.24 & 1.81 & -0.98 \\
\bottomrule
\end{tabular}
\end{table}

\begin{revblock}
\linelabel{app:foundation_vlm_metricsLN}
\autoref{tab:main_ci} reports 95\% confidence intervals for the clean \acc{} and \mce{} of \autoref{tab:experiments_main_condensed}, obtained by a non-parametric bootstrap over test images (1000 resamples).
The intervals are narrow for the large-sample domains (e.g.\ \texttt{Handheld}, $\pm0.01$ on \acc{}) and wider for the 400-image domains (\texttt{Driving}, \texttt{People}; up to $\pm0.05$).
Because all models in a domain are evaluated on the same images, we also test each domain's best-model claim with a paired bootstrap of the difference from the leader; the outcome is summarised in \autoref{sec:evalmodels}.

\begin{table}[tb]
\centering
\ifhighlight\color{red}\fi
\scriptsize
\caption[Bootstrap confidence intervals for the main experiment]{\ifhighlight\color{red}\fi Clean balanced accuracy and mean corruption error of the five foundation VLMs (cf.\ \autoref{tab:experiments_main_condensed}) with 95\% bootstrap confidence intervals over test images (1000 resamples). Values are written $v\pm h$, where $h$ is the larger half-width of the (possibly asymmetric) interval, so the interval is contained in $[v-h, v+h]$; \mce{} is relative to \texttt{CLIP (ViT-L/14)}.}
\label{tab:main_ci}
\begin{tabular}{p{0.23\textwidth}|>{\centering\arraybackslash}p{0.09\textwidth}>{\centering\arraybackslash}p{0.09\textwidth}|>{\centering\arraybackslash}p{0.09\textwidth}>{\centering\arraybackslash}p{0.09\textwidth}|>{\centering\arraybackslash}p{0.09\textwidth}>{\centering\arraybackslash}p{0.09\textwidth}}
\toprule
 & \multicolumn{2}{c}{\texttt{Driving}} & \multicolumn{2}{|c}{\texttt{Handheld}} & \multicolumn{2}{|c}{\texttt{Manufacturing}} \\
Model & Acc\,$\uparrow$ & mCE\,$\downarrow$ & Acc\,$\uparrow$ & mCE\,$\downarrow$ & Acc\,$\uparrow$ & mCE\,$\downarrow$ \\
\midrule
ALIGN (B) & 0.86$\pm$0.04 & 1.05$\pm$0.10 & 0.65$\pm$0.01 & 1.91$\pm$0.04 & 0.80$\pm$0.02 & 1.16$\pm$0.06 \\
CLIP (ViT-L/14) & 0.74$\pm$0.04 & 1.00$\pm$0.00 & \textbf{0.85$\pm$0.01} & \textbf{1.00$\pm$0.00} & 0.80$\pm$0.02 & 1.00$\pm$0.00 \\
GEMMA 3-4B & 0.92$\pm$0.03 & 0.61$\pm$0.08 & 0.80$\pm$0.01 & 1.30$\pm$0.03 & \textbf{0.91$\pm$0.02} & \textbf{0.74$\pm$0.04} \\
LLAVA-1.6 7B & \textbf{0.93$\pm$0.03} & \textbf{0.54$\pm$0.07} & 0.38$\pm$0.01 & 2.51$\pm$0.06 & 0.81$\pm$0.03 & 1.03$\pm$0.09 \\
SigLip (B/16) & 0.80$\pm$0.04 & 1.09$\pm$0.12 & 0.53$\pm$0.01 & 2.17$\pm$0.05 & 0.71$\pm$0.02 & 1.16$\pm$0.08 \\
\midrule
 & \multicolumn{2}{c}{\texttt{Medical}} & \multicolumn{2}{|c}{\texttt{People}} & \multicolumn{2}{|c}{\texttt{Satellite}} \\
Model & Acc\,$\uparrow$ & mCE\,$\downarrow$ & Acc\,$\uparrow$ & mCE\,$\downarrow$ & Acc\,$\uparrow$ & mCE\,$\downarrow$ \\
\midrule
ALIGN (B) & 0.71$\pm$0.03 & 2.64$\pm$0.38 & 0.65$\pm$0.05 & 1.20$\pm$0.14 & 0.75$\pm$0.02 & 1.75$\pm$0.10 \\
CLIP (ViT-L/14) & \textbf{0.97$\pm$0.01} & \textbf{1.00$\pm$0.00} & 0.60$\pm$0.05 & 1.00$\pm$0.00 & 0.85$\pm$0.02 & \textbf{1.00$\pm$0.00} \\
GEMMA 3-4B & 0.88$\pm$0.02 & 1.48$\pm$0.22 & 0.74$\pm$0.04 & 0.91$\pm$0.08 & \textbf{0.86$\pm$0.02} & 1.22$\pm$0.06 \\
LLAVA-1.6 7B & 0.62$\pm$0.04 & 3.19$\pm$0.47 & \textbf{0.78$\pm$0.04} & \textbf{0.66$\pm$0.07} & 0.82$\pm$0.02 & 1.36$\pm$0.08 \\
SigLip (B/16) & 0.59$\pm$0.03 & 3.42$\pm$0.55 & 0.58$\pm$0.05 & 1.14$\pm$0.09 & 0.76$\pm$0.02 & 1.77$\pm$0.10 \\
\bottomrule
\end{tabular}

\end{table}
\end{revblock}

\section{Detailed Results on Model Architecture}
\label{app:architecture_models_metrics}

\noindent
\autoref{tab:architecture_models_metrics} reports the full robustness results for \clip{} variants with different architectural configurations, as discussed in \autoref{sec:evalarchitecture}.
All models are trained on the same dataset by \texttt{OpenAI}, ensuring consistent pretraining conditions, but differ in backbone type (ResNet vs. ViT), input resolution, and patch size.

\begin{table}
\centering
\tiny 
\caption[Full robustness metrics for \clip{} architectural variants]{Robustness evaluation across \clip{} architectural variants with \mce{}, \rce{} and \mfr{} relative to \texttt{CLIP (ViT-L/14)}.}
\label{tab:architecture_models_metrics}
\begin{tabular}{p{0.17\textwidth}>{\centering\arraybackslash}p{0.05\textwidth}>{\centering\arraybackslash}p{0.05\textwidth}>{\centering\arraybackslash}p{0.05\textwidth}>{\centering\arraybackslash}p{0.05\textwidth}|>{\centering\arraybackslash}p{0.05\textwidth}>{\centering\arraybackslash}p{0.05\textwidth}>{\centering\arraybackslash}p{0.05\textwidth}>{\centering\arraybackslash}p{0.05\textwidth}}
\toprule
 & \multicolumn{4}{c}{\texttt{Driving}} & \multicolumn{4}{|c}{\texttt{Handheld}} \\
Model & Acc\,$\uparrow$ & mCE\,$\downarrow$ & rCE\,$\downarrow$ & mFR\,$\downarrow$ & Acc\,$\uparrow$ & mCE\,$\downarrow$ & rCE\,$\downarrow$ & mFR\,$\downarrow$ \\
\midrule
ResNet-101 & 0.64 & 1.51 & 3.60 & 1.05 & 0.77 & 1.58 & 1.62 & 1.62 \\
ResNet-50 & 0.71 & 1.33 & 5.01 & 1.23 & 0.73 & 1.71 & 1.44 & 1.72 \\
ViT-B/16 & 0.76 & 0.99 & 1.46 & 0.82 & 0.82 & 1.25 & 1.18 & 1.25 \\
ViT-B/32 & \textbf{0.83} & 0.99 & 6.40 & 0.79 & 0.75 & 1.56 & 1.70 & 1.55 \\
ViT-L/14 (baseline) & 0.74 & 1.00 & 1.00 & 1.00 & 0.86 & 1.00 & 1.00 & 1.00 \\
ViT-L/14-336 & 0.78 & \textbf{0.85} & \textbf{0.72} & \textbf{0.77} & \textbf{0.87} & \textbf{0.92} & \textbf{0.73} & \textbf{0.90} \\
\midrule
 & \multicolumn{4}{c}{\texttt{Manufacturing}} & \multicolumn{4}{|c}{\texttt{Medical}} \\
Model & Acc\,$\uparrow$ & mCE\,$\downarrow$ & rCE\,$\downarrow$ & mFR\,$\downarrow$ & Acc\,$\uparrow$ & mCE\,$\downarrow$ & rCE\,$\downarrow$ & mFR\,$\downarrow$ \\
\midrule
ResNet-101 & 0.76 & 1.20 & 2.05 & 1.24 & 0.75 & 2.35 & 1.51 & 1.66 \\
ResNet-50 & 0.66 & 1.40 & 1.66 & 1.30 & 0.75 & 2.51 & 1.20 & 1.86 \\
ViT-B/16 & 0.63 & 1.34 & \textbf{0.82} & 1.09 & 0.79 & 2.25 & 1.36 & 1.61 \\
ViT-B/32 & 0.70 & 1.31 & 1.94 & 1.36 & 0.86 & 1.97 & 1.75 & 1.56 \\
ViT-L/14 (baseline) & 0.78 & 1.00 & 1.00 & \textbf{1.00} & \textbf{0.97} & 1.00 & 1.00 & 1.00 \\
ViT-L/14-336 & \textbf{0.81} & \textbf{0.91} & 0.88 & \textbf{1.00} & \textbf{0.97} & \textbf{0.89} & \textbf{0.79} & \textbf{0.85} \\
\midrule
 & \multicolumn{4}{c}{\texttt{People}} & \multicolumn{4}{|c}{\texttt{Satellite}} \\
Model & Acc\,$\uparrow$ & mCE\,$\downarrow$ & rCE\,$\downarrow$ & mFR\,$\downarrow$ & Acc\,$\uparrow$ & mCE\,$\downarrow$ & rCE\,$\downarrow$ & mFR\,$\downarrow$ \\
\midrule
ResNet-101 & 0.61 & 1.15 & 8.94 & 1.13 & 0.74 & 1.87 & 13.21 & 1.81 \\
ResNet-50 & 0.64 & 1.08 & 6.69 & 1.16 & 0.73 & 1.94 & 14.44 & 1.89 \\
ViT-B/16 & 0.60 & 1.09 & 4.45 & 1.04 & 0.80 & 1.40 & 8.20 & 1.32 \\
ViT-B/32 & \textbf{0.74} & \textbf{0.89} & 9.11 & 1.11 & 0.76 & 1.60 & 9.04 & 1.41 \\
ViT-L/14 (baseline) & 0.60 & 1.00 & 1.00 & 1.00 & 0.85 & 1.00 & \textbf{1.00} & 1.00 \\
ViT-L/14-336 & 0.61 & 0.96 & \textbf{0.81} & \textbf{0.91} & \textbf{0.86} & \textbf{0.96} & 1.30 & \textbf{0.89} \\
\bottomrule
\end{tabular}

\end{table}

\section{Detailed Results on Pretraining Data}
\label{app:trainingdata_models_metrics}
\autoref{tab:trainingdata_models_metrics} provides the complete results for all \texttt{ViT-L/14} models evaluated in \autoref{sec:evaltrainingdata}, comparing robustness across six different pretraining datasets and six application domains.
We report clean \acc{}, \mce{}, \rce{}, and \mfr{} for each model-domain pair.

This detailed version complements the condensed summary in the main paper (\autoref{tab:trainingdata_summary}) and highlights how robustness trends vary significantly by use case and corruption type.
In particular, some models (e.g., trained on \texttt{MetaCLIP}, \texttt{DFN2B}) show strong performance in select domains but lack consistency, while others (e.g., trained on \texttt{CommonPool}, \texttt{DataComp XL}) demonstrate more stable robustness profiles across diverse scenarios.

\begin{table}[tb]
\centering
\tiny 
\caption[Full robustness metrics for different \clip{} pretraining datasets]{Pretraining-data-focused robustness results for \texttt{ViT-L/14} variants with \mce{}, \rce{} and \mfr{} relative to \texttt{OpenAI} baseline.}
\label{tab:trainingdata_models_metrics}
\begin{tabular}{p{0.17\textwidth}>{\centering\arraybackslash}p{0.05\textwidth}>{\centering\arraybackslash}p{0.05\textwidth}>{\centering\arraybackslash}p{0.05\textwidth}>{\centering\arraybackslash}p{0.05\textwidth}|>{\centering\arraybackslash}p{0.05\textwidth}>{\centering\arraybackslash}p{0.05\textwidth}>{\centering\arraybackslash}p{0.05\textwidth}>{\centering\arraybackslash}p{0.05\textwidth}}
\toprule
 & \multicolumn{4}{c}{\texttt{Driving}} & \multicolumn{4}{|c}{\texttt{Handheld}} \\
Dataset & Acc\,$\uparrow$ & mCE\,$\downarrow$ & rCE\,$\downarrow$ & mFR\,$\downarrow$ & Acc\,$\uparrow$ & mCE\,$\downarrow$ & rCE\,$\downarrow$ & mFR\,$\downarrow$ \\
\midrule
CommonPool & \textbf{0.93} & \textbf{0.60} & 4.33 & \textbf{0.52} & 0.92 & 0.82 & 0.95 & 0.82 \\
DFN2B & 0.85 & 0.76 & 3.17 & 0.53 & \textbf{0.93} & 0.75 & 0.87 & 0.77 \\
DataComp XL & 0.89 & 0.72 & 4.10 & 0.63 & \textbf{0.93} & \textbf{0.73} & \textbf{0.79} & \textbf{0.71} \\
LAION400M & 0.89 & 0.75 & 5.44 & 0.67 & 0.89 & 1.05 & 1.17 & 1.02 \\
MetaCLIP FullCC & 0.63 & 1.56 & 2.27 & 0.72 & 0.91 & 0.80 & 0.87 & 0.82 \\
OpenAI (baseline) & 0.74 & 1.00 & \textbf{1.00} & 1.00 & 0.86 & 1.00 & 1.00 & 1.00 \\
\midrule
 & \multicolumn{4}{c}{\texttt{Manufacturing}} & \multicolumn{4}{|c}{\texttt{Medical}} \\
Dataset & Acc\,$\uparrow$ & mCE\,$\downarrow$ & rCE\,$\downarrow$ & mFR\,$\downarrow$ & Acc\,$\uparrow$ & mCE\,$\downarrow$ & rCE\,$\downarrow$ & mFR\,$\downarrow$ \\
\midrule
CommonPool & 0.91 & 0.64 & 1.06 & 0.91 & 0.91 & 1.28 & 0.80 & 1.14 \\
DFN2B & \textbf{0.95} & \textbf{0.50} & 0.81 & 0.67 & 0.86 & 1.68 & 1.02 & 1.12 \\
DataComp XL & 0.90 & 0.66 & 1.01 & 0.82 & 0.74 & 2.26 & \textbf{0.57} & 1.05 \\
LAION400M & 0.88 & 0.69 & 0.93 & 0.75 & 0.69 & 2.70 & 1.03 & 1.63 \\
MetaCLIP FullCC & 0.87 & 0.67 & \textbf{0.63} & \textbf{0.60} & 0.87 & 1.42 & 0.84 & \textbf{0.86} \\
OpenAI (baseline) & 0.78 & 1.00 & 1.00 & 1.00 & \textbf{0.97} & \textbf{1.00} & 1.00 & 1.00 \\
\midrule
 & \multicolumn{4}{c}{\texttt{People}} & \multicolumn{4}{|c}{\texttt{Satellite}} \\
Dataset & Acc\,$\uparrow$ & mCE\,$\downarrow$ & rCE\,$\downarrow$ & mFR\,$\downarrow$ & Acc\,$\uparrow$ & mCE\,$\downarrow$ & rCE\,$\downarrow$ & mFR\,$\downarrow$ \\
\midrule
CommonPool & 0.50 & 1.29 & 3.56 & 1.16 & \textbf{0.91} & 0.91 & 3.20 & 0.92 \\
DFN2B & 0.66 & 0.97 & 2.57 & 1.14 & 0.89 & 1.04 & 1.81 & 1.01 \\
DataComp XL & 0.48 & 1.39 & 6.12 & 1.09 & 0.88 & 0.94 & \textbf{0.99} & 0.97 \\
LAION400M & \textbf{0.67} & \textbf{0.95} & 4.65 & 1.06 & 0.85 & 1.19 & 4.18 & 1.16 \\
MetaCLIP FullCC & 0.62 & 1.10 & 8.87 & 1.14 & 0.89 & \textbf{0.86} & 1.09 & \textbf{0.83} \\
OpenAI (baseline) & 0.60 & 1.00 & \textbf{1.00} & \textbf{1.00} & 0.85 & 1.00 & 1.00 & 1.00 \\
\bottomrule
\end{tabular}

\end{table}

\section{Additional Robustness Plots}
\label{app:robustness_plots}

The following figures display \acc{} under varying corruption severity for the five application domains not shown in the main paper (\texttt{Driving} results are presented in \autoref{fig:robustness_autonomous}). These plots present the complete per-domain results referenced in Section~\ref{sec:evalmodels}.

\begin{figure}[ht]
    \centering
    \includegraphics[width=\textwidth]{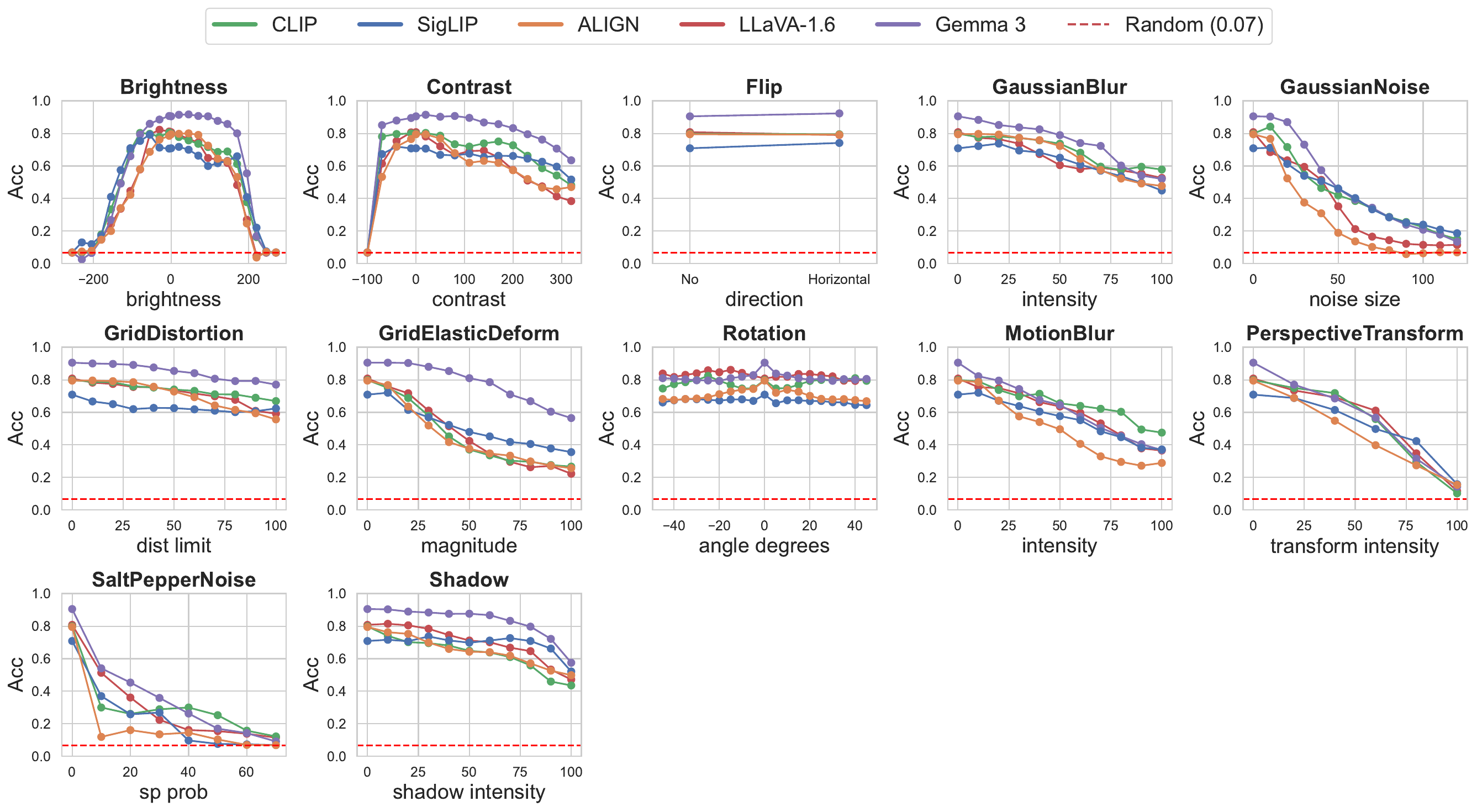}
    \caption[Robustness metrics for \texttt{Manufacturing}]{Relative balanced accuracy under corruption for \texttt{Manufacturing}.}
    \label{fig:robustness_manufacturing}
\end{figure}

\begin{figure}[tbp]
    \centering
    \includegraphics[width=\textwidth]{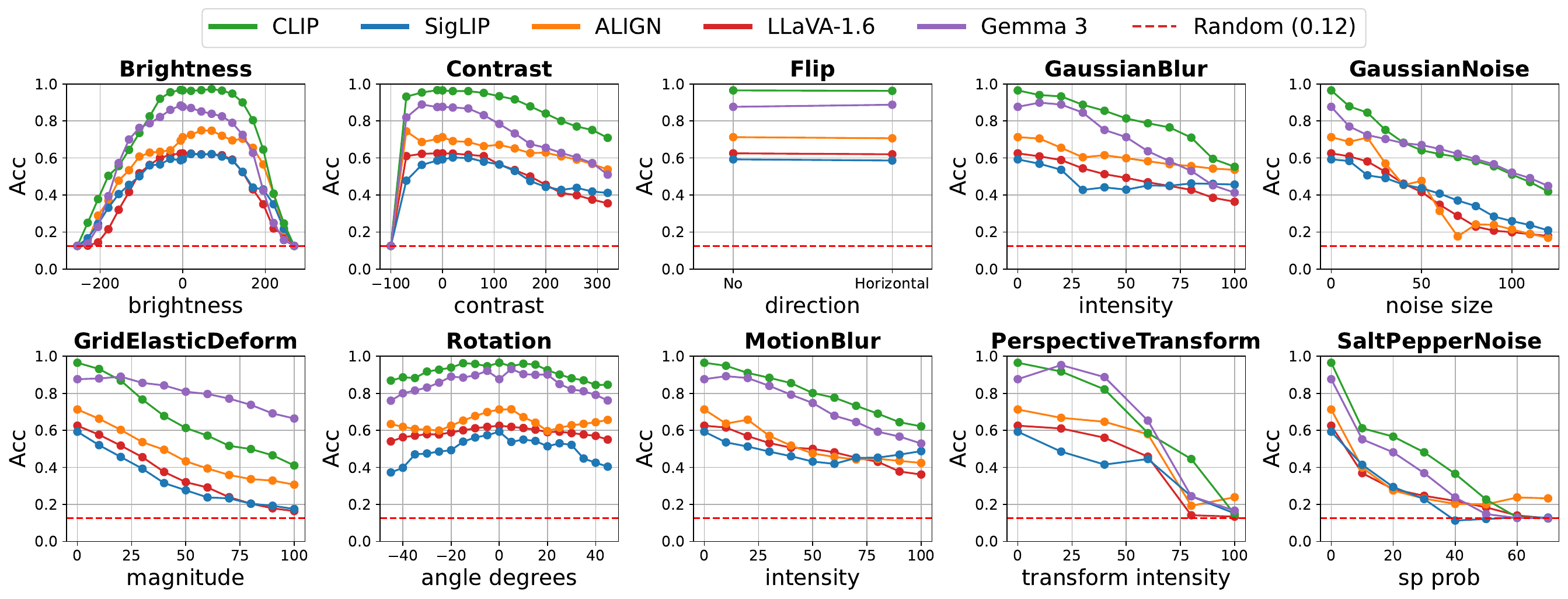}
    \caption[Robustness metrics for \texttt{Medical}]{Relative balanced accuracy under corruption for \texttt{Medical}.}
    \label{fig:robustness_medical}
\end{figure}

\begin{figure}[tbp]
    \centering
    \includegraphics[width=\textwidth]{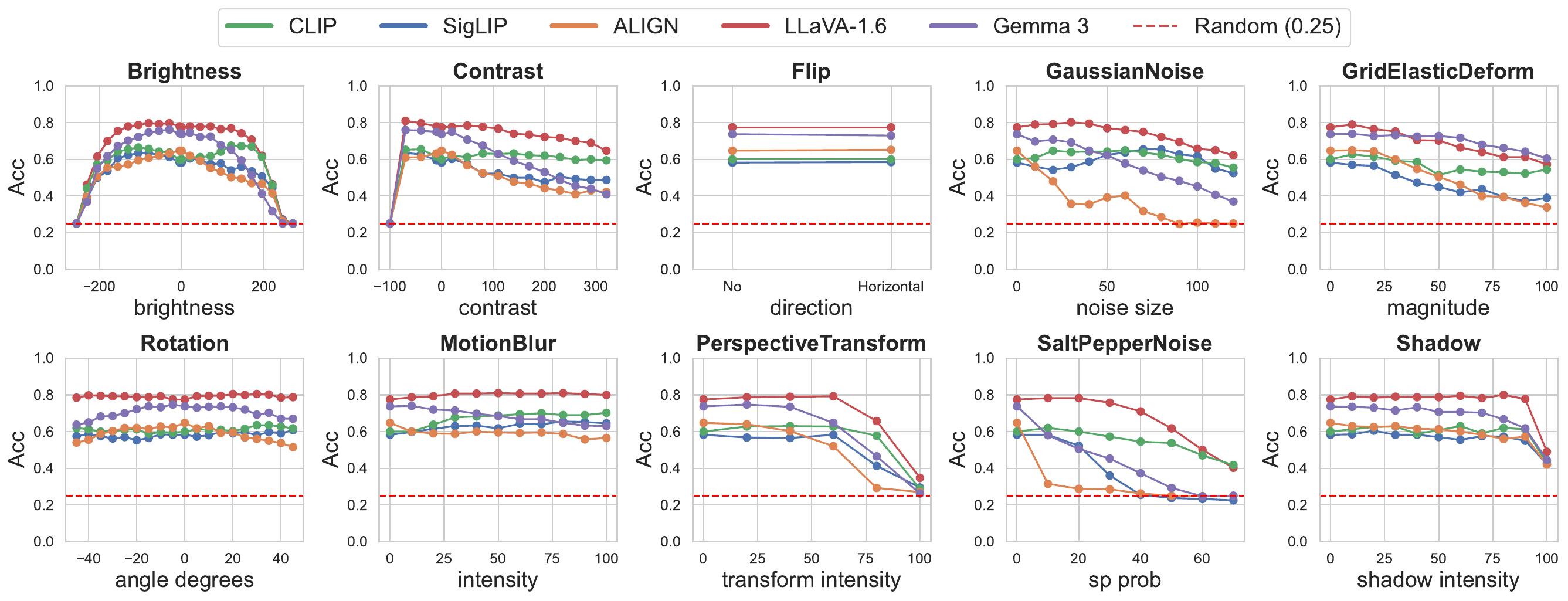}
    \caption[Robustness metrics for \texttt{People}]{Relative balanced accuracy under corruption for \texttt{People}.}
    \label{fig:robustness_people}
\end{figure}

\begin{figure}[tbp]
    \centering
    \includegraphics[width=\textwidth]{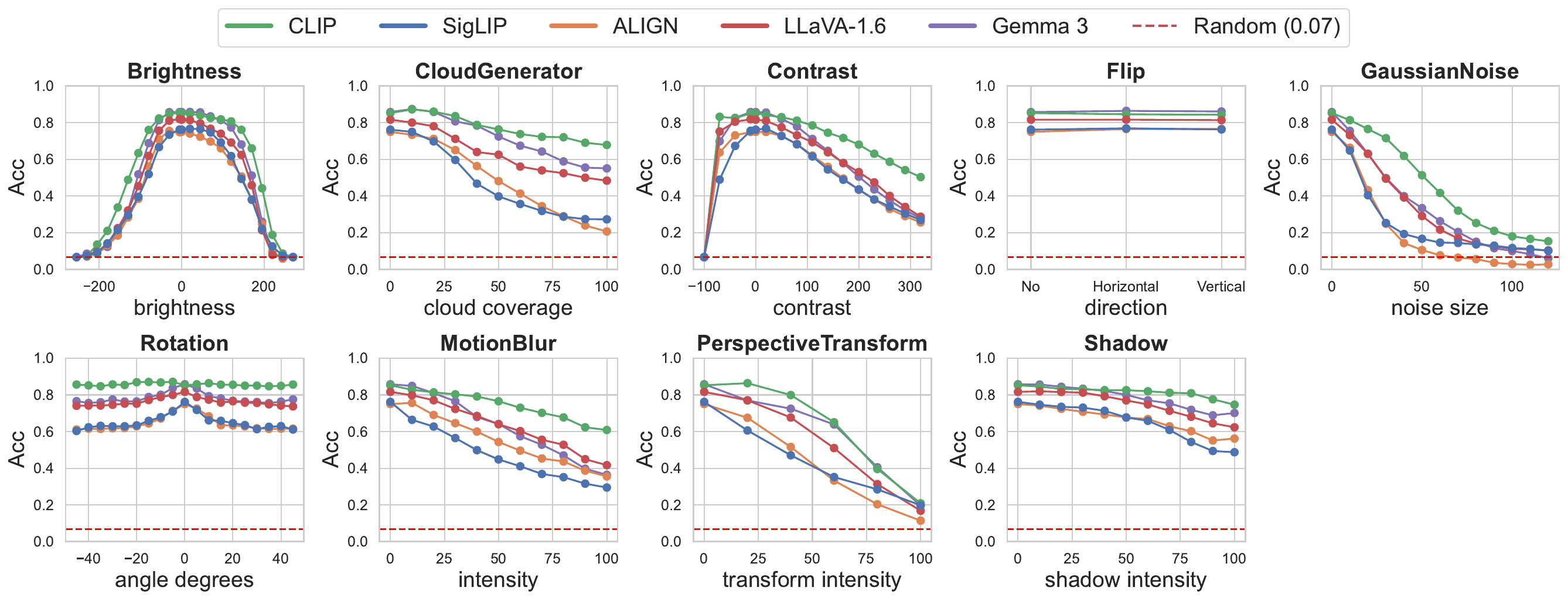}
    \caption[Robustness metrics for \texttt{Satellite}]{Relative balanced accuracy under corruption for \texttt{Satellite}.}
    \label{fig:robustness_satellite}
\end{figure}

\begin{figure}[tbp]
    \centering
    \includegraphics[width=\textwidth]{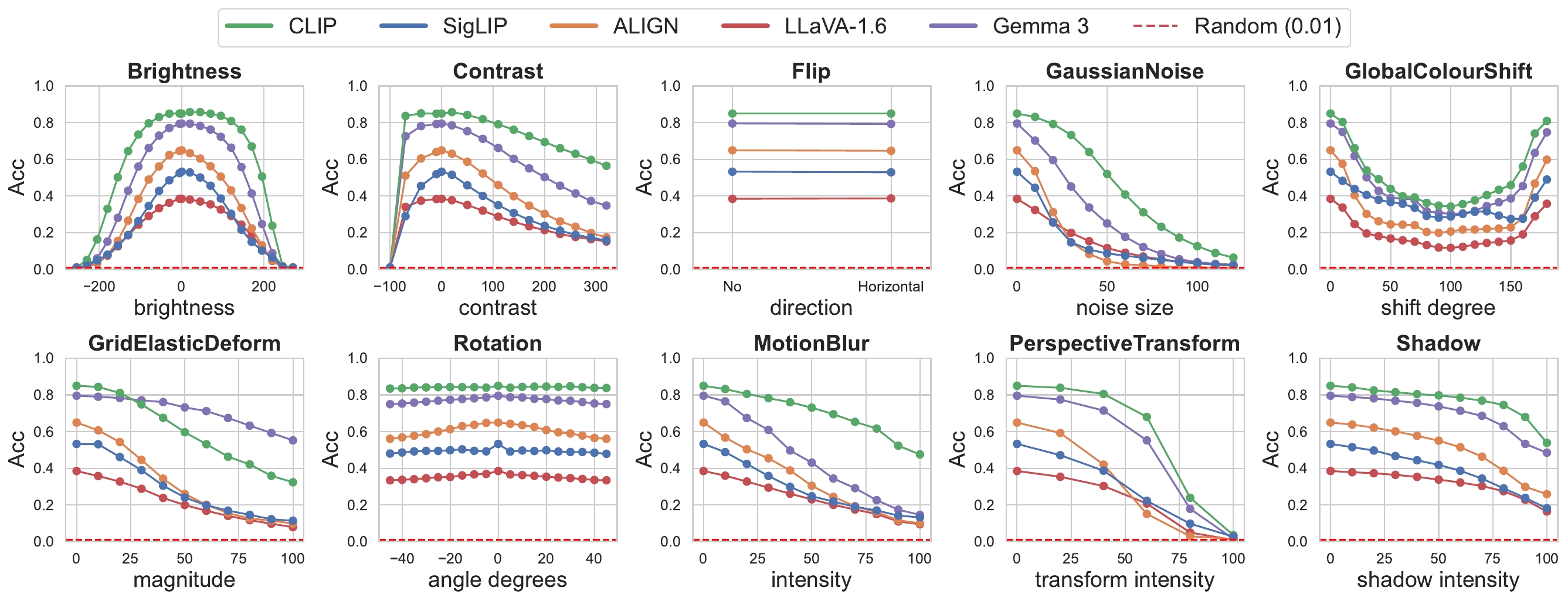}
    \caption[Robustness metrics for \texttt{Handheld}]{Relative balanced accuracy under corruption for \texttt{Handheld}.}
    \label{fig:robustness_handheld}
\end{figure}

\section{Corruption Method Visualizations and Descriptions}
\label{appendix:corruption_visuals}

This appendix contains visual examples and the short descriptions of the predefined corruption methods used in the framework. 
The same brief descriptions are used in prompt construction (see~\ref{app:prompts}) and can also be found in \autoref{tab:corruption_methods} below.

\begin{center}
\footnotesize 
\begin{longtable}{l}
\caption{Synthetic Corruption Methods with Descriptions}
\label{tab:corruption_methods}
\endfirsthead

\multicolumn{1}{c}{\begin{scriptsize}\texttt{Continued from previous page}\end{scriptsize}} \\
\endhead

\multicolumn{1}{c}{\begin{scriptsize}\texttt{Continued on next page}\end{scriptsize}} \\
\endfoot

\endlastfoot

\scriptsize
\texttt{Gaussian Blur:} Smoothens the image by blurring it, reducing fine details or noise. \\
\includegraphics[width=1.0\textwidth]{images_examples_GaussianBlur.pdf} \\

\scriptsize
\texttt{Rotation:} Rotates the image by a specified angle, keeping its contents intact. \\
\includegraphics[width=1.0\textwidth]{images_examples_ImageRotation.pdf} \\

\scriptsize
\texttt{Gaussian Noise:} Adds random, fine-grained noise (Gaussian) to simulate sensor noise. \\
\includegraphics[width=1.0\textwidth]{images_examples_GaussianNoise.pdf} \\

\scriptsize
\texttt{Salt and Pepper Noise:} Adds random white and black dots to the image, mimicking noisy pixels. \\
\includegraphics[width=1.0\textwidth]{images_examples_SaltPepperNoise.pdf} \\

\scriptsize
\texttt{Color Shift:} Adjusts the overall color balance of the image, shifting its tones globally. \\
\includegraphics[width=1.0\textwidth]{images_examples_GlobalColourShift.pdf} \\

\scriptsize
\texttt{Contrast:} Alters the difference between light and dark areas to make the image appear more or less vivid. \\
\includegraphics[width=1.0\textwidth]{images_examples_Contrast.pdf} \\

\scriptsize
\texttt{Brightness:} Changes the overall lightness or darkness of the image. \\
\includegraphics[width=1.0\textwidth]{images_examples_Brightness.pdf} \\

\scriptsize
\texttt{Rain:} Adds synthetic raindrop effects or streaks to mimic rainy conditions. \\
\includegraphics[width=1.0\textwidth]{images_examples_Rain.pdf} \\

\scriptsize
\texttt{Shadow:} Adds synthetic shadows to an image to simulate lighting conditions. \\
\includegraphics[width=1.0\textwidth]{images_examples_Shadow.pdf} \\

\scriptsize
\texttt{Motion Blur:} Blurs the image to simulate movement, as if the camera or object was in motion. \\
\includegraphics[width=1.0\textwidth]{images_examples_MotionBlur.pdf} \\

\scriptsize
\texttt{Grid Distortion:} Distorts the image by applying a grid-like warping effect, bending specific areas. \\
\includegraphics[width=1.0\textwidth]{images_examples_GridDistortion.pdf} \\

\scriptsize
\texttt{Elastic Deformation:} Applies a rubber-sheet-like deformation to the image, bending it smoothly. \\
\includegraphics[width=1.0\textwidth]{images_examples_GridElasticDeformation.pdf} \\

\scriptsize
\texttt{Perspective Transform.:} Warps images by changing its perspective, as if viewed from a different angle. \\
\includegraphics[width=1.0\textwidth]{images_examples_PerspectiveTransformation.pdf} \\

\scriptsize
\texttt{Cloud Generator:} Overlays or generates cloud-like textures in the image, simulating an overcast sky. \\
\includegraphics[width=1.0\textwidth]{images_examples_CloudGenerator.pdf} \\

\scriptsize
\texttt{Horizontal/Vertical Flip:} Flips the image along the horizontal/vertical axis (mirroring it). \\
\includegraphics[width=1.0\textwidth]{images_examples_ImageFlip.pdf} \\

\end{longtable}
\end{center}

\clearpage

\bibliographystyle{elsarticle-harv}
\bibliography{references}

\fi



\end{document}